\documentclass[11pt]{article}
\usepackage{mahasamut}
\begin{document}
\makereporttitle
  {Inthanon OCR}
  {Thai Document and Handwriting Recognition with a 0.85B-Parameter Model}
  {Phurinat~Polasa\textsuperscript{1}, Thanapon~Thanadunpremdet\textsuperscript{1}, Pattarapol~Vanitchayakitpaiboon\textsuperscript{1},\\ Phatthanasak~Kraiduang\textsuperscript{1}, Kritpawit~Soongswang\textsuperscript{1}, Narabodee~Rodjananant\textsuperscript{1},\\ Phasin~Petluechai\textsuperscript{1}, and Saksorn~Ruangtanusak\textsuperscript{2}}
  {\textsuperscript{1}Mahasamut Lab, Thailand\qquad \textsuperscript{2}SCB DataX, Thailand}
  {\href{mailto:purinut1986@gmail.com}{purinut1986@gmail.com}, \href{mailto:thanaponchanal@gmail.com}{thanaponchanal@gmail.com}, \href{mailto:pattarapol.van@gmail.com}{pattarapol.van@gmail.com}, \href{mailto:poeurmessi67@gmail.com}{poeurmessi67@gmail.com},\par
   \href{mailto:konsoo@hotmail.com}{konsoo@hotmail.com}, \href{mailto:martnarabodee@gmail.com}{martnarabodee@gmail.com}, \href{mailto:poomphasin@gmail.com}{poomphasin@gmail.com}, \href{mailto:saksorn.ruang@gmail.com}{saksorn.ruang@gmail.com}}
\begin{reportabstract}
We describe Inthanon OCR, a vision-language model with 853M parameters that reads Thai documents, Thai handwriting and marked regions of a page. It is the open parser OvisOCR3, fine-tuned on public, synthetic and private school data and then trained with three small rounds of reinforcement learning. On ThaiOCRBench, with small images enlarged for all systems, it scores 69.02, against 49.85 for OvisOCR3 and 63.00 for Typhoon OCR 2 2B, which has 2.6 times as many parameters. The lead over Typhoon is 6.03 points (95\% confidence interval 4.74 to 7.29), or 4.84 (3.62 to 6.05) when the HTML tables of both have the same line layout. About half of the 6.03 points comes from two key information tasks for which we wrote training questions in the style of the benchmark. In page parsing we find no clear gain over the base model. On the Thai pages of MDPBench Inthanon OCR scores 86.5 and OvisOCR3 85.9, and on the Thai pages of SEA-DocBench the errors are 0.086 and 0.083; neither difference is significant. On OmniDocBench it scores 95.54, below the 96.04 of OvisOCR3, and on olmOCR-bench 83.2, below OvisOCR3 (83.8) and Typhoon (84.8). It is ahead of Typhoon on MDPBench, OmniDocBench and SEA-DocBench, but on the Thai pages of MDPBench alone that lead is not significant. The final model missed one of the limits we had set on our own test pages. We kept it as an exception, decided before we knew its public scores. We report what helped and what did harm in training, including a reward that taught the model to write tables where there are none. ThaiOCRBench guided the whole development, so its scores are development results and not results on an unseen test.

\projectresources
\end{reportabstract}
\section{Introduction}

Open models for reading documents have become small and accurate. Several parsers with about one billion parameters or fewer now convert a page to Markdown with tables and formulas \cite{ovis2,ovis3,paddle}, and Typhoon OCR 2 brings this approach to Thai in two sizes, 2B and 0.8B \cite{typhoon2}. ThaiOCRBench \cite{tob} is a benchmark of 13 Thai tasks that range from reading a line to answering questions about a diagram. Typhoon OCR 2 2B has the highest published score on it among the small open models we know of: 59.91 on the original images, and 62.9 on enlarged ones \cite{typhooncard}. Much larger models score higher: the benchmark paper reports 61.5 for Qwen2.5-VL 72B and 77.7 for the closed model Gemini 2.5 Pro. Typhoon OCR 2 0.8B is far behind the 2B model, at 36.43.

\begin{figure}[!htbp]
\centering
\begin{minipage}[c]{.50\linewidth}\fcolorbox{OceanRule}{white}{\includegraphics[width=.97\linewidth]{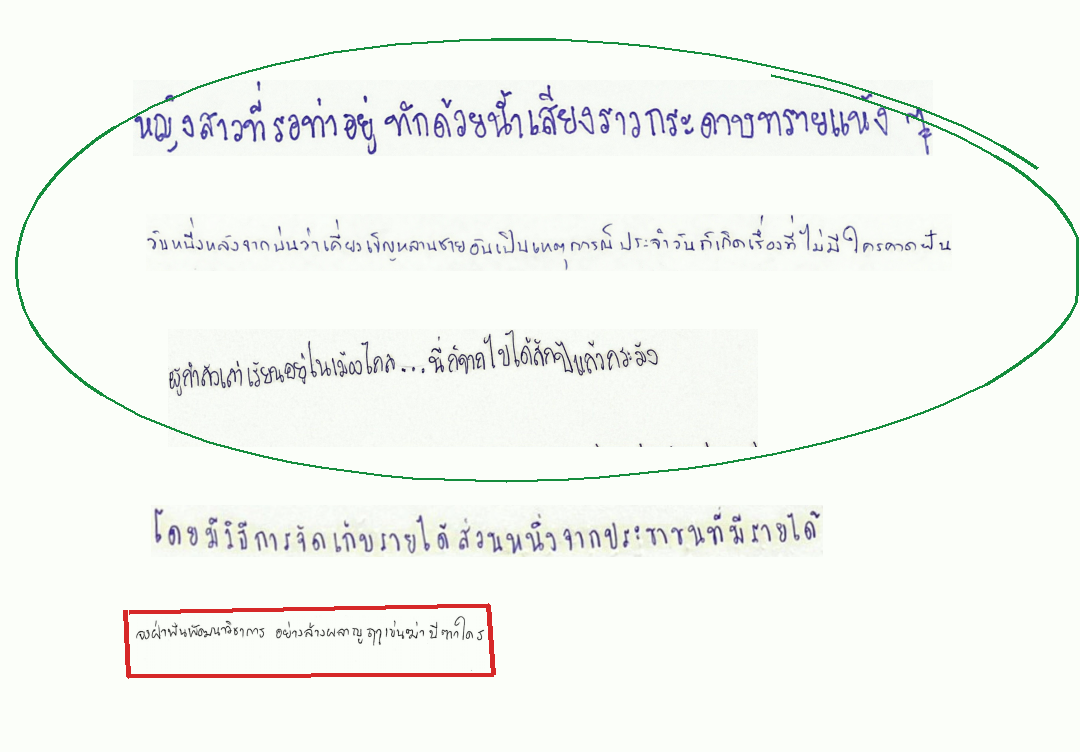}}\end{minipage}\hfill
\begin{minipage}[c]{.47\linewidth}\footnotesize\raggedright
{\sffamily\bfseries\color{OceanNavy}Request}\\ Transcribe only the text circled in green.\\[3pt]
{\sffamily\bfseries\color{OceanNavy}Correct answer}\\ \thai{หญิงสาวที่รอท่าอยู่ทักด้วยน้ำเสียงราวกระดาษทรายแห้งๆ}\\ \thai{วันหนึ่งหลังจากบ่นว่าเคี่ยวเข็ญหลานชายอันเป็นเหตุการณ์ประจำวันก็เกิดเรื่องที่ไม่มีใครคาดฝัน}\\ \thai{ผู้กำลังเล่าเรียนอยู่เมืองไกล}...\thai{นี่ก็จากไปได้สักปีแล้วกระมัง}\\[3pt]
{\sffamily\bfseries\color{OceanNavy}Inthanon OCR {\normalfont\sffamily\color{Muted}(character error rate 13.2\%)}}\\ \thai{หญิงสาวที่รอท่าอยู่ทักด้วยน้ำเสียงราวกระดาบทรายแห้ง}\\ \thai{รับหนึ่งหลังจากบ่นว่าเลี้ยงเชิญหลานชายอันเป็นเหตุการณ์ประจำวันก็เกิดเรื่องที่ไม่มีใครคาดฝัน}\\ \thai{ครูสาวเล่าเรียนอยู่ในเมืองไกล}...\thai{นี่คิดไปได้สักปีแล้วคมัง}\\[3pt]
{\sffamily\bfseries\color{OceanNavy}Typhoon OCR 2 2B {\normalfont\sffamily\color{Muted}(19.0\%)}}\\ \thai{หญิงสาวที่รอท่าอยู่ ทักด้วยน้ำเสียงราวกระดานทรายแห้ง}\\ \thai{วันหนึ่งหลังจากนั้นว่าเสียงหญิงหลานชายอันเป็นเหตุการณ์ประจำวันก็เกิดเรื่องที่ไม่ใคร่คาดฝัน}\\ \thai{ผู้กล่าวเล่าเรียนอยู่ในห้องใด}...\thai{นึกคิดไปได้สักพักแล้วกระจ้อ}
\end{minipage}
\caption{\textbf{Reading only what is marked.} A page from our marked-region test (Section~\ref{sec:hand}). The handwriting is from the iApp corpus \cite{iapp} (Apache 2.0). The test uses two public copies of this corpus, and only one states this licence. We chose this page for \(\theta_0\), the weights after the first stage (Section~\ref{sec:avg}): of the 14 pages made only from that copy, it was the one with an error rate closest to the median of \(\theta_0\). The final model does worse than its own median (8.0\%) here. Both systems return only the three circled lines, and both misread some words.}\label{figure:circle}
\end{figure}

Our interest is in Thai schoolwork, where a model has to read handwriting, reproduce it without correcting the spelling, and often read only the part of a page that a student or teacher has circled (Fig.~\ref{figure:circle}). Such a model should be small enough to serve cheaply. We therefore ask how far a model with fewer than one billion parameters can be taken by supervised fine-tuning and a small amount of reinforcement learning, using public data, data generated by our own scripts, private school documents labelled by the base model itself, and a small set of mathematics problems with typed labels.

We start from OvisOCR3 \cite{ovis3}, which reads printed Thai pages well but handwriting poorly. The work has two stages. In the first, we fine-tune it in two runs, average their weights, continue from that average in two shorter runs, and average again (Fig.~\ref{figure:pipeline}). This gives most of the gain in handwriting and question answering. In the second, one more supervised run and three rounds of reinforcement learning work on page parsing, which the first stage had not improved. The resulting model, Inthanon OCR, raises the ThaiOCRBench score of its base model from 49.85 to 69.02 with enlarged images, and its score on handwriting from 21.96 to 56.61.

The report makes three contributions.
\begin{itemize}[leftmargin=1.4em,itemsep=1pt,topsep=2pt]
\item A Thai document model with 853M parameters that scores higher on ThaiOCRBench than a model 2.6 times its size, although that benchmark also guided our development, and keeps most of the page-parsing ability of its base model (Section~\ref{sec:results}).
\item A record of twelve development runs and the reinforcement learning that followed, with our reading of what helped and what did harm (Section~\ref{sec:lessons}).
\item Evidence that the line layout of tables alone can move the score on one ThaiOCRBench task by 28 points, with a comparison that removes the effect (Section~\ref{sec:layout}).
\end{itemize}

\section{Related work}

\textbf{Thai document recognition.} Typhoon OCR \cite{typhoon1} and Typhoon OCR 2 \cite{typhoon2} are the main systems we compare with. Typhoon OCR 2 2B starts from Infinity-Parser2-Flash \cite{infinity} and the 0.8B model from OvisOCR2 \cite{ovis2}; both are trained on 420,327 supervised examples followed by reinforcement learning. Our first stage uses at most 169,418 examples in a run and 454,216 over four runs, many of them repeated, and the supervised run of the second stage uses 85,223. Our reinforcement learning is small, with about 4,000 prompts in each round. Wayu-Paxa-OCR-Zero \cite{wayu} is the work closest to ours in aim. It adapts a parser with 0.9B parameters to printed and handwritten Thai with synthetic pages only. We did not compare against it. ThaiOCRBench \cite{tob}, whose measures come from OCRBench v2 \cite{ocrbench2}, and the Thai part of MDPBench \cite{mdp} are the main public tests.

\textbf{Small document parsers.} OvisOCR3 \cite{ovis3} is built on Qwen3.5-0.8B \cite{qwen} and outputs Markdown with HTML tables and LaTeX formulas. OmniDocBench \cite{odb} and olmOCR-bench \cite{olm} measure this kind of parsing, mainly for English and Chinese. SEA-Vision \cite{sea} adds Southeast Asian languages, including Thai. Like the Typhoon report \cite{typhoon2}, we call its document part SEA-DocBench. ViP-LLaVA \cite{vipllava} showed that a vision-language model can follow marks drawn on an image, an idea we use for handwriting.

\textbf{Weight averaging.} Interpolating fine-tuned weights with their base model \cite{wiseft} and averaging several fine-tuned models \cite{soups} can improve accuracy at no cost at inference time. Differences between weights can also be added or scaled \cite{taskarith}. We average models from runs on overlapping data, and after each round of reinforcement learning we keep only half of the change.

\textbf{Reinforcement learning.} GRPO \cite{grpo} samples several answers to each prompt and strengthens those that score above the mean of their group. Typhoon OCR 2 \cite{typhoon2} also ends with reinforcement learning, and olmOCR 2 \cite{olm2} trains a document reader with rewards from unit tests that a program checks. We use a small version of GRPO with rewards computed by a program.

\section{Inthanon OCR}

\subsection{Model and tasks}

Inthanon OCR keeps the architecture, tokeniser and image processor of OvisOCR3. A vision encoder with 12 layers of width 768 reads the image in patches of 16 by 16 pixels, and each group of 2 by 2 patches becomes one input token of the language model. The language model has 24 layers of width 1,024, of which every fourth uses full attention and the others linear attention. The model has 853M parameters in total. Typhoon OCR 2 0.8B has the same number, and Typhoon OCR 2 2B has 2,213M.

The text of the prompt selects the task. Pages are read with the page prompt of OvisOCR3, unchanged, which returns Markdown with HTML tables and LaTeX formulas. Handwritten lines have a Thai prompt that asks for the text exactly as written and forbids spelling correction. Marked regions are requested by describing the mark, including its colour if the page has more than one. A region can also be given as a box with coordinates from 0 to 1,000. Questions, charts, receipts and key information use free-form prompts. Appendix~\ref{app:prompts} gives the page prompt and examples of the others. Decoding is greedy.

\subsection{Training data}\label{sec:data}

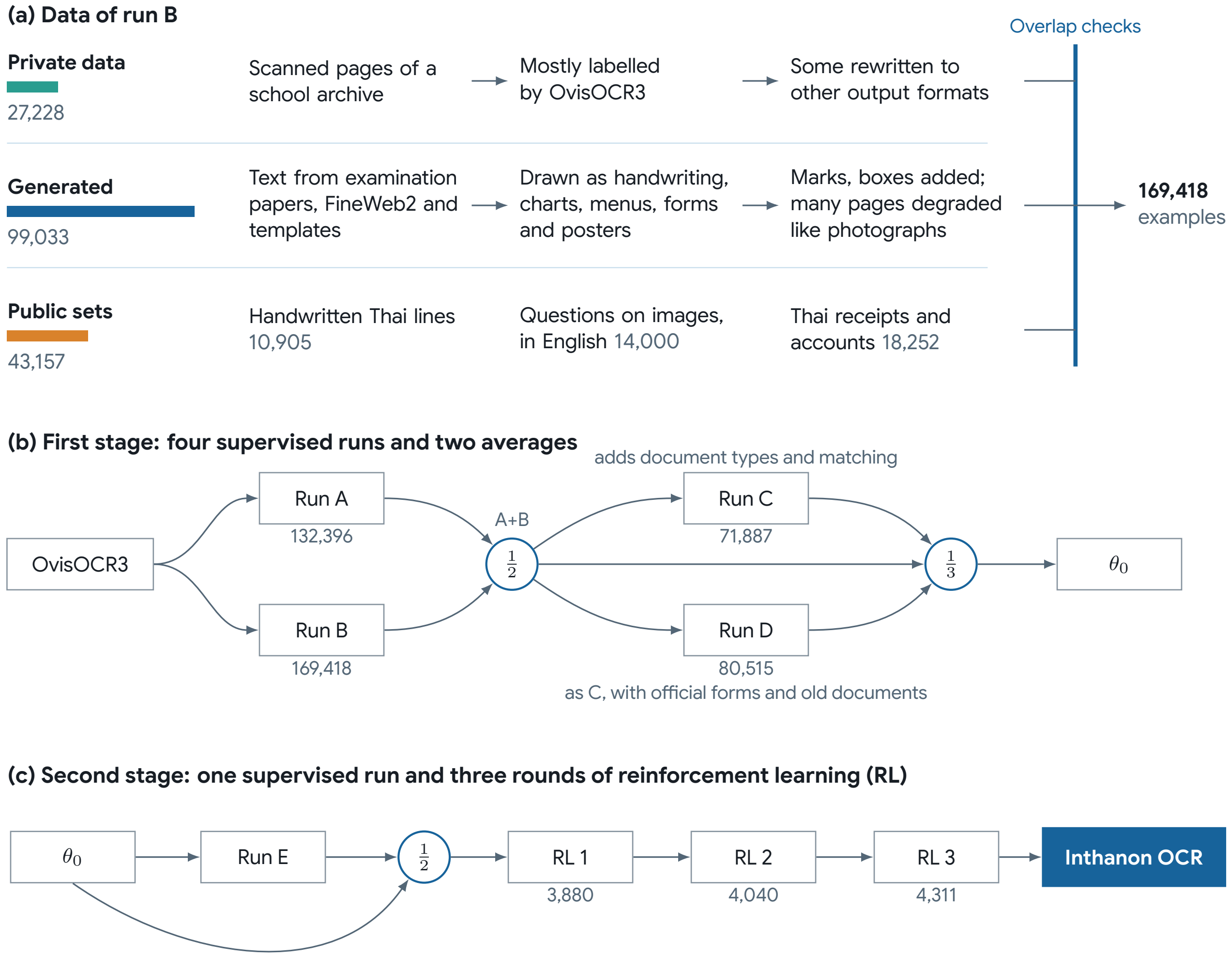
\begin{figure}[!htbp]
\centering
\begin{tikzpicture}[x=1mm,y=1mm,font=\sffamily\fontsize{8}{9.8}\selectfont,text=Ink,
  stage/.style={anchor=west,align=left,text width=31mm,inner sep=0pt},
  run/.style={draw=Muted!70,line width=.5pt,fill=white,minimum width=17mm,minimum height=7mm,inner sep=2pt},
  mean/.style={circle,draw=OceanBlue,line width=.8pt,fill=white,minimum size=7mm,inner sep=0pt},
  note/.style={align=center,text=Muted,inner sep=1.5pt,font=\sffamily\fontsize{7.3}{9}\selectfont},
  flow/.style={draw=Muted,line width=.6pt,-{Latex[length=1.7mm,width=1.3mm]}},
  panel/.style={anchor=west,inner sep=0pt,font=\sffamily\bfseries\fontsize{8.6}{10}\selectfont}]
\newcommand{\sm}[1]{{\color{Muted}#1}}
\node[panel] at (0,9) {(a) Data of run B};
\foreach \y/\n/\c/\w/\col in {0/Private data/27{,}228/7.0/FigGreen,-17/Generated/99{,}033/25.6/OceanBlue,-34/Public sets/43{,}157/11.1/FigOrange}{
  \node[anchor=west,inner sep=0pt] at (0,\y+2.6) {\textbf{\n}};
  \fill[\col] (0,\y-1.6) rectangle ++(\w,1.5);
  \node[anchor=west,inner sep=0pt,text=Muted] at (0,\y-4.4) {\c};}
\foreach \y in {-8.5,-25.5} \draw[OceanRule,line width=.4pt] (0,\y)--(134,\y);
\node[stage] (a1) at (33,0) {Scanned pages of a\\school archive};
\node[stage] (a2) at (70,0) {Mostly labelled\\by OvisOCR3};
\node[stage] (a3) at (107,0) {Some rewritten to\\other output formats};
\node[stage] (b1) at (33,-17) {Text from examination\\papers, FineWeb2 and\\templates};
\node[stage] (b2) at (70,-17) {Drawn as handwriting,\\charts, menus, forms\\and posters};
\node[stage] (b3) at (107,-17) {Marks, boxes added;\\many pages degraded\\like photographs};
\node[stage] (c1) at (33,-34) {Handwritten Thai lines\\\sm{10,905}};
\node[stage] (c2) at (70,-34) {Questions on images,\\in English \sm{14,000}};
\node[stage] (c3) at (107,-34) {Thai receipts and\\accounts \sm{18,252}};
\foreach \y in {0,-17} {\draw[flow] (63.5,\y)--(68.5,\y); \draw[flow] (100.5,\y)--(105.5,\y);}
\draw[OceanBlue,line width=1.6pt] (146,5)--(146,-39);
\node[note,text=OceanBlue,anchor=south] at (146,5.5) {Overlap checks};
\foreach \y in {0,-17,-34} \draw[draw=Muted,line width=.6pt] (139,\y)--(146,\y);
\draw[flow] (146,-17)--(153,-17);
\node[anchor=west,align=left,inner sep=0pt] at (154.5,-17) {\textbf{169,418}\\\sm{examples}};
\begin{scope}[yshift=-66mm]
\node[panel] at (0,16.5) {(b) First stage: four supervised runs and two averages};
\node[run,minimum width=20mm] (o) at (10,0) {OvisOCR3};
\node[run] (ra) at (43,9) {Run A}; \node[run] (rb) at (43,-9) {Run B};
\node[mean] (m1) at (69,0) {$\tfrac12$};
\node[run] (rc) at (101,9) {Run C}; \node[run] (rd) at (101,-9) {Run D};
\node[mean] (m2) at (129,0) {$\tfrac13$};
\node[run] (f) at (152,0) {$\theta_0$};
\draw[flow] (o.east) to[out=0,in=180] (ra.west); \draw[flow] (o.east) to[out=0,in=180] (rb.west);
\draw[flow] (ra.east) to[out=0,in=135] (m1); \draw[flow] (rb.east) to[out=0,in=225] (m1);
\draw[flow] (m1) to[out=35,in=180] (rc.west); \draw[flow] (m1) to[out=-35,in=180] (rd.west); \draw[flow] (m1)--(m2);
\draw[flow] (rc.east) to[out=0,in=135] (m2); \draw[flow] (rd.east) to[out=0,in=225] (m2); \draw[flow] (m2)--(f);
\node[note,anchor=north] at (ra.south) {132,396}; \node[note,anchor=north] at (rb.south) {169,418};
\node[note,anchor=south] at (rc.north) {adds document types and matching};
\node[note,anchor=north] at (rc.south) {71,887};
\node[note,anchor=north] at (rd.south) {80,515\\as C, with official forms and old documents};
\node[note,anchor=south] at (69,4.6) {A+B};
\end{scope}
\begin{scope}[yshift=-106mm]
\node[panel] at (0,11) {(c) Second stage: one supervised run and three rounds of reinforcement learning (RL)};
\node[run] (t0) at (9,0) {$\theta_0$}; \node[run] (re) at (35,0) {Run E}; \node[mean] (ms) at (57,0) {$\tfrac12$};
\node[run] (r1) at (77,0) {RL 1}; \node[run] (r2) at (102,0) {RL 2}; \node[run] (r3) at (127,0) {RL 3};
\node[run,draw=OceanBlue,fill=OceanBlue,text=white,minimum width=25mm,minimum height=8mm] (g) at (154,0) {\textbf{Inthanon OCR}};
\draw[flow] (t0)--(re); \draw[flow] (re)--(ms); \draw[flow] (t0.south) to[out=-35,in=-125] (ms); \draw[flow] (ms)--(r1);
\draw[flow] (r1)--(r2); \draw[flow] (r2)--(r3); \draw[flow] (r3)--(g);
\node[note,anchor=north] at (r1.south) {3,880}; \node[note,anchor=north] at (r2.south) {4,040}; \node[note,anchor=north] at (r3.south) {4,311};
\end{scope}
\end{tikzpicture}
\caption{\textbf{From the data to the final weights.} (a) Sources of run B, with bars in proportion to the number of examples. The green bar shows private data: the school archive and 862 examples from 431 mathematics problems with typed labels, which come from our own earlier research. The labels of 1,737 typeset pages come from their PDF files. Section~\ref{sec:overlap} describes which parts were filtered for text shared with the tests and which were only checked. None of the labels we made ourselves come from a larger model. (b) Runs A and B start from OvisOCR3, and the shorter runs C and D start from their average, A+B. Circles are equal averages of the weights that enter them. Numbers are examples per epoch. (c) Run E continues from \(\theta_0\). After each round of reinforcement learning half of the change is kept, and the numbers are prompts. The change of round 1 was measured from \(\theta_0\) and added to the average of \(\theta_0\) and run E (Section~\ref{sec:rl}).}\label{figure:pipeline}
\end{figure}

We made twelve development runs, numbered 1 to 12 (Section~\ref{sec:lessons}). The first stage uses the last four, which we call A (run 9), B (run 10), C (run 11) and D (run 12). ``A+B'' stands for the average of the weights of A and B. Runs A and B are full runs from OvisOCR3. Runs C and D are shorter and continue from A+B. Table~\ref{table:data} lists the training data of the four runs, and Fig.~\ref{figure:pipeline} shows how the data were made. Runs C and D repeat 35\% of each group of run B and add examples for tasks on which A+B was still weak: document types, key information mapping (matching field names with a list of given values) and, in run D, blank official forms and old documents in English. Handwriting, real or in handwriting fonts, accounts for 46\% of the examples in run A and 36\% in run B. Appendix~\ref{app:data} breaks down run B by task and source.

\begin{table}[!htbp]
\centering
\caption{\textbf{Training examples per epoch.} ``Self-labelled'' pages carry the output of OvisOCR3 as their label. Mathematics problems and page replay are counted twice because each example is used twice per epoch. The first block is in all runs. The second was added in run B and the third in runs C and D, its last two rows in run D only.}\label{table:data}
\small
\setlength{\tabcolsep}{4pt}
\begin{tabularx}{\linewidth}{@{}>{\raggedright\arraybackslash}p{0.215\linewidth}>{\raggedright\arraybackslash}Xrrrr@{}}
\toprule
Group & Origin & Run A & Run B & Run C & Run D\\
\midrule
Handwritten lines & iApp Thai handwriting \cite{iapp}, real & 10,905 & 10,905 & 3,817 & 3,817\\
Synthetic lines & 18 handwriting fonts, 20\% with spelling errors & 15,119 & 15,119 & 5,292 & 5,292\\
Synthetic pages & as above, 2 to 6 lines, or real lines joined into one page & 18,881 & 18,881 & 6,608 & 6,608\\
Mathematics problems & scanned Thai competition papers, typed labels & 862 & 862 & 302 & 302\\
Page replay & school documents, typed and handwritten, self-labelled & 14,972 & 14,972 & 5,240 & 5,240\\
Page tasks & the same pages, rewritten to other output formats & 9,657 & 9,657 & 3,380 & 3,380\\
Questions on pages & synthetic charts, menus, forms, receipts & 17,000 & 17,000 & 5,950 & 5,950\\
Marked regions & handwritten lines on composed pages & 6,000 & 6,000 & 2,100 & 2,100\\
Handwriting questions & ``read item 3'', ``read line 5'', ``read all'' & 10,000 & 10,000 & 3,500 & 3,500\\
Infographics, diagrams & synthetic, Thai & 15,000 & 15,000 & 5,250 & 5,250\\
Public visual questions & CoSyn-400K \cite{cosyn}, The Cauldron \cite{cauldron,infovqa,ai2d,mapqa}, English & 14,000 & 14,000 & 4,900 & 4,900\\
\midrule
Reading inside a box & synthetic posters (8,033) and typeset pages of the school archive (1,737), Thai & -- & 9,770 & 3,420 & 3,420\\
Key information & synthetic nutrition labels, rewritten forms & -- & 9,000 & 3,150 & 3,150\\
Receipts & Thai-Synth-Receipts \cite{receipts} & -- & 10,000 & 3,500 & 3,500\\
Accounting documents & Netra \cite{netra}, synthetic Thai & -- & 8,252 & 2,888 & 2,888\\
\midrule
Document types & Netra, RVL-CDIP \cite{rvl}, our own synthetic pages and scanned examination pages & -- & -- & 5,890 & 5,890\\
Matching given values & synthetic nutrition labels, menus, receipts & -- & -- & 6,700 & 6,700\\
Official forms & 36 blank forms of Thai agencies, most in English, and pages of other types, for which the form names are offered as wrong answers & -- & -- & -- & 1,800\\
Old documents in English & olmOCR-mix-1025 \cite{olmmix}: letters, mathematics books & -- & -- & -- & 6,828\\
\midrule
Total & & 132,396 & 169,418 & 71,887 & 80,515\\
\bottomrule
\end{tabularx}
\end{table}

\subsection{Construction of the labels}

\textbf{Real handwriting.} The iApp corpus \cite{iapp}, which joins the BEST 2019 competition set and the Thai Handwritten Free Dataset by Wang, is the only real Thai handwriting with human labels in our training data. It has no writer identities, and its 13,550 lines contain only 5,323 distinct sentences, so a random split would place the same sentence in both the training and the test set. We split by sentence into 10,905 lines for training, 1,330 for validation and 1,309 for testing. Six lines that occur in ThaiOCRBench were dropped. The school documents below also contain handwriting, but with labels from OvisOCR3.

\textbf{Synthetic handwriting.} Synthetic lines draw their text from Thai examination papers and FineWeb2 \cite{fineweb} and are rendered in 18 handwriting fonts. One line in five contains a deliberate misspelling, taken from a list of 38 errors common among students or made by swapping similar consonants and tone marks, and the label keeps the error. The aim is a model that copies what is on the paper, since a teacher needs to see the mistake.

\textbf{Marked regions.} Handwritten lines are placed on a page and one to three of them receive a hand-drawn loop, a box or a highlighter stroke. The label is the text of the marked lines only. Some pages carry two marks in different colours, and the prompt names one of them.

\textbf{Page replay.} School documents from a private archive, used with the permission of its owner, were labelled by OvisOCR3 before any fine-tuning. They are lecture slides, exercises, reports and handwritten notes, in Thai and English. In a random sample of 40 pages from the largest folder, about a third contained handwriting. We call this page replay: the model keeps practising what it could already do, so that it does not forget it while it learns new tasks, as in learning without forgetting \cite{lwf}. The same pages, with the same labels rewritten, also serve as examples of other output formats. We labelled 7,916 pages and trained on 7,486. The others belong to documents that we keep for a future test of handwriting. The pages may contain personal information about students. They are not redistributed, and Section~\ref{sec:limits} explains what this means for release.

\textbf{Document types and matching.} A document-type question offers eight names, and each name is the right answer in about one in eight of the questions that offer it. The blank forms come from 44 templates of eight kinds, such as birth and marriage certificates, published by Thai agencies and free of personal data. About three quarters of the templates are the English versions of Thai forms. One template of each kind is held out for testing, which leaves 36. In a matching question the model pairs the fields of a label or a receipt with a list of given values. Appendix~\ref{app:samples} shows examples of the generated images.

\textbf{Public sets.} From The Cauldron we use AI2D, InfographicVQA, MapQA and TQA \cite{tqa}, with at most two questions per image. The old documents in English are 6,282 pages of letters from the Library of Congress, whose human transcriptions the authors of the data set cleaned with a language model, and 546 pages of mathematics books, which the authors of the data set transcribed with GPT-4.1.

\subsection{Overlap with the tests}\label{sec:overlap}

\textbf{Text.} For synthetic lines, synthetic pages, posters, infographics, diagrams, the typeset pages of the school archive and the menu lines used for matching, we dropped any text that shared a string of 13 characters with an answer in ThaiOCRBench. The mathematics problems, the public receipts and the public English questions passed the same rule. We also compared with our own handwriting test lines. For the synthetic lines and pages the rule removed 19,144 candidate lines, many of them examination questions that also occur in ThaiOCRBench. Lines of the iApp corpus were dropped if the whole line occurs in an answer of the ThaiOCRBench handwriting task. For the accounting documents the rule of 13 characters proved too strict, because stock phrases such as ``abbreviated tax invoice'' occur on almost every page. There we dropped a page if it shared a run of at least 30 characters or more than a quarter of its 13-character strings with the benchmark. For the old documents in English we dropped the collections and books that occur in olmOCR-bench and any page that contains a sentence tested there.

\textbf{Not filtered.} We did not apply this filter to the page-replay labels, to the synthetic questions on charts, menus, forms and nutrition labels, or to document-type questions, whose answers are only names of types. For the page-replay and nutrition labels, which are the most likely to overlap, we measured the overlap after training. For 5 of the 2,808 questions of ThaiOCRBench, at least half of the 13-character strings of the answer occur somewhere in the page-replay labels. The synthetic nutrition labels share many field names with the benchmark, because the law prescribes them, and some common values. For 13 of the 201 key information extraction questions, one training label contains at least half of the pairs of field and value in the answer, for example one serving per pack.

\textbf{Wording of requests.} We took the wording of many training requests from ThaiOCRBench. Many of them end with the closing sentence that all its questions share, which asks for a concise answer without explanation. The key information requests use its JSON template. Six short requests, such as ``What does the text in the image say?'', are the same word for word and cover 84 of the 2,808 questions. The model is therefore used to the way this benchmark asks, which other systems may not be.

\textbf{Images.} After the first stage we compared its 185,867 distinct training images with the images of ThaiOCRBench, MDPBench, OmniDocBench and SEA-DocBench, by file hash and by a 256-bit perceptual hash. No file was identical. Five pairs were similar, all of them nearly empty pages, and the four we looked at show different documents. The check can miss some copies: to test it, we made 480 smaller and more strongly compressed copies of test images, and it found 83\% of them. We repeated the check for the new pages of run E and for the prompts of all three rounds of reinforcement learning (Sections~\ref{sec:repair} and~\ref{sec:rl}). Again no file was identical. Four pairs were similar, all of them nearly empty pages that show different documents.

\subsection{Supervised fine-tuning}

Each run trains all parameters for one epoch with AdamW \cite{adamw} and batch size 64. The peak learning rate is \(5\times10^{-6}\) for runs A and B, which start from the released OvisOCR3 weights, and \(3\times10^{-6}\) for runs C and D, which start from the average of A and B. The loss covers only the answer. Answers longer than 4,096 tokens are dropped. Page images whose longer side is below 1,600 pixels are enlarged to that size. On four NVIDIA B200 GPUs the runs take 2.7, 3.5, 1.6 and 1.8 hours, together 38.1 GPU-hours before rounding. The eight earlier runs, described in Section~\ref{sec:lessons}, are not included in this figure. Appendix~\ref{app:config} gives all settings.

\subsection{Weight averaging}\label{sec:avg}

With \(\bar\theta_{AB} = \tfrac{1}{2}(\theta_A + \theta_B)\), from which runs C and D were trained, the result of the first stage is
\begin{equation}
\theta_0 = \tfrac{1}{3}\left(\bar\theta_{AB} + \theta_{C} + \theta_{D}\right).
\end{equation}
We chose this average among eight by its score on ThaiOCRBench. Appendix~\ref{app:dev} lists all eight and estimates how much this choice raises the score by luck.

\subsection{Repairing page parsing}\label{sec:repair}

The average \(\theta_0\) read handwriting far better than OvisOCR3 but parsed some pages less well. The labels for page replay come from OvisOCR3 itself, so they can keep its skill but not improve it. We therefore added pages whose labels come from another source and trained one more supervised run, E, from \(\theta_0\) with a peak learning rate of \(3\times10^{-6}\). It takes 30\% of most groups of run B, a quarter of the document-type, matching and form questions, 9,000 examples of page replay, and four new groups. Together these are 85,223 examples, trained for one epoch with the settings of runs C and D. We left out the old documents with the page prompt, because in a trial run they taught the model to drop tables: their transcripts are plain text. The new groups are:
\begin{itemize}[leftmargin=1.4em,itemsep=1pt,topsep=2pt]
\item 9,000 synthetic pages with tables or formulas, printed from HTML, so that the label is known exactly. Many tables have merged cells.
\item 6,306 tables cut out of articles in PubMed Central under CC BY or CC0, with labels from the publisher's XML. Tables that share a row of text with OmniDocBench or olmOCR-bench were dropped.
\item 689 scanned book pages with tables from olmOCR-mix-1025 \cite{olmmix}, used twice.
\item 9,608 pages with the layout prompt of OvisOCR3, which returns boxes and text in JSON. About half keep the answer of OvisOCR3. The others keep its boxes but take the text from the reference transcript.
\end{itemize}
The next stage starts from \(\theta_S=\tfrac12(\theta_0+\theta_E)\).

\subsection{Reinforcement learning}\label{sec:rl}

Supervised training teaches the model to copy one answer. Reinforcement learning instead scores its own answers and makes the better ones more likely. Before using it we checked that there was something to gain: on 180 held-out pages with tables, the best of eight sampled answers had a mean table score (TEDS \cite{teds}, from 0 to 1) of 0.891, against 0.838 for the greedy answer. This is an upper limit, because the best answer was picked with the reference in hand.

We use a small version of GRPO \cite{grpo}. In each step the current model answers 32 prompts eight times at temperature 0.8. Let \(r_{gi}\) be the reward of answer \(i\) to prompt \(g\), and \(\bar r_g\) and \(s_g\) the mean and the standard deviation of the eight rewards of that prompt. Groups in which the largest and the smallest reward differ by less than 0.02 are skipped. With the \(K\) groups that remain, the loss is
\begin{equation}
L=-\frac{1}{8K}\sum_{g,i} A_{gi}\,\frac{\log\pi_\theta(y_{gi})}{\max(|y_{gi}|,128)},\qquad A_{gi}=\frac{r_{gi}-\bar r_g}{\max(s_g,\,0.05)},
\end{equation}
where \(\log\pi_\theta(y_{gi})\) is the log-probability of the whole answer at temperature 0.8 and \(|y_{gi}|\) its length in tokens. The floor of 128 tokens keeps short answers from dominating a step. One AdamW step on all weights follows, with a learning rate of \(2\times10^{-6}\) and no penalty for moving away from the start model. The answers are always sampled from the current weights, so no importance ratio is needed. Table~\ref{table:rlconfig} gives the other settings.

\textbf{Reward.} All rewards lie between 0 and 1 and are computed by a program, without a judge model. The similarity of two texts is one minus their edit distance divided by the length of the longer one. For pages, tags, spaces and the signs \$, \# and * are removed first. The table score is the mean TEDS over the tables of the reference. A missing table counts as 0, and header cells count as ordinary cells. A page with tables gets 0.6 times the table score plus 0.4 times the similarity of the text. A page without tables gets the similarity of the text. From round 2 on, each table more than the reference has multiplies the reward by 0.85. In round 1 the first extra table was free and each further one multiplied it by 0.9 (Section~\ref{sec:rllesson}). Part of the pages use the layout prompt. Their answer is turned into text before scoring, and gets 0 if it is not JSON. In a set of table tasks in round 3, an answer that loses the header cells is multiplied by 0.8. Handwritten lines and questions are scored by text similarity. An answer that does not end gets 0.

\textbf{Rounds.} Three rounds lead to the final model. Round 1 has one run of 120 steps from \(\theta_0\). Rounds 2 and 3 have two runs each, with different random seeds, of 120 and 150 steps. They start from \(\theta_1\) and \(\theta_2\). After each round we take only part of the change:
\begin{align}
\theta_1 &= \theta_S + \tfrac12\,(\theta_{\mathrm{RL1}}-\theta_0), &
\theta_2 &= \theta_1 + \tfrac12\,(\bar\theta_{\mathrm{RL2}}-\theta_1), &
\theta_3 &= \theta_2 + \tfrac12\,(\bar\theta_{\mathrm{RL3}}-\theta_2),
\end{align}
where \(\bar\theta\) is the average of the two runs of a round. The final model is \(\theta_3\). The training steps of run E and the three rounds took 24.7 GPU-hours, on B200 GPUs except for round 1, which ran on H200 GPUs. This excludes loading, testing and the rounds that we dropped.

\textbf{Data.} Round 1 uses 3,880 prompts from our training files, with no label written by OvisOCR3 alone. Round 2 uses 4,040, about half of its page prompts without a table. These pages without tables come from page replay, so their labels were written by OvisOCR3. Some of them are used again in round 3. Round 3 uses 4,311, of which 1,611 are new pages:
\begin{itemize}[leftmargin=1.4em,itemsep=1pt,topsep=2pt]
\item 771 scanned Thai book pages from Thai Wikisource and 340 from English Wikisource. Their text was typed or corrected by volunteers (CC BY-SA 4.0).
\item 500 Chinese pages from MonkeyDoc \cite{monkeydoc}. Their label is the reading of OvisOCR3 or of \(\theta_2\), kept only if the two agree and if it contains the text blocks supplied with the data. Those blocks were written by Qwen2.5-VL 72B. We use them only to accept or reject a page, never as a label.
\end{itemize}
A Wikisource page is kept only if the reading of one of the two models matches the label by at least 80\%. This removes pages whose text does not belong to the scan, but also the pages that both models read worst. New pages that share a run of 24 characters with any of the five public benchmarks were dropped.

\subsection{Choice of the final model}\label{sec:choice}

We compared candidates only on our own held-out sets: tables from books and journals, marked regions, handwriting questions, forms, old documents, and, for round 3, 100 Thai, 84 English and 100 Chinese pages, the Thai and English ones from books that are not in the training data. The limits were written down before the scores of the round were known. A candidate also had to pass three tests of side effects on ordinary pages: tables written where there is none, tables missed, and text that moved away from the reading of OvisOCR3. The pages of these three tests come from page replay, so the supervised runs may have seen them, and their reference is the output of OvisOCR3. Table~\ref{table:limits} lists the limits. The text error in it is one minus the similarity defined in Section~\ref{sec:rl}. The held-out book pages passed the same filter as the training pages, so the hardest pages are missing from them too.

\textbf{One test was added because of a public result.} In round 2 the average of the two runs passed all the limits we had at that time, and we scored it on the public benchmarks. OmniDocBench showed that it left out tables. We then added the test for missed tables, which this average fails, and took half of the change instead. The choice of \(\theta_2\) therefore depends on a public result.

\textbf{The final model fails one of these limits.} No candidate of round 3 passed all of them. \(\theta_3\) passed every limit but one: its text error on 84 held-out English book pages is 6.7\%, above the limit of 6.2\%. For \(\theta_2\) it is 5.7\%, and the difference is not significant (1.0 points, $-$0.8 to 3.7). Two pages from mathematics books, which the model reads almost entirely wrongly, account for most of it. On the 100 held-out Thai book pages the error falls from 7.6\% to 6.3\% (difference $-$1.3 points, $-$1.7 to $-$1.0), and it is 11.8\% for OvisOCR3. By our own rule \(\theta_2\) would have been the final model. Because Thai is our main goal we made an exception and kept \(\theta_3\). We took this decision before scoring it on any public benchmark, and agreed to report it whatever those scores would be.

Our own rules do not make the public benchmarks unseen tests. We scored intermediate models on them between rounds, studied the errors, and changed the reward and the data as a result (Section~\ref{sec:rllesson}). Table~\ref{table:interm} gives these scores. The goal also changed on the way. We first wanted to beat OvisOCR3 on all five benchmarks. Before any result of round 3 we made the Thai parts of ThaiOCRBench, MDPBench and SEA-DocBench the main goal. We report all five in full.

\Needspace{7\baselineskip}
\section{Experiments and results}\label{sec:results}

\subsection{Evaluation setup}

\textbf{Scoring.} Table~\ref{table:bench} lists the tests, and Table~\ref{table:taskdesc} explains the 13 tasks of ThaiOCRBench. For ThaiOCRBench we use the official scorer with one repair: two program errors, caused by very deeply nested answers, now count as an answer that cannot be parsed instead of stopping the program. MDPBench, OmniDocBench, olmOCR-bench and SEA-DocBench are run with the evaluation code published by the Typhoon team, which includes the image-based formula score CDM \cite{cdm} and TEDS \cite{teds} for tables. All vision-language models are served by vLLM \cite{vllm} version 0.34 with greedy decoding. The character error rate (CER) is the number of wrong, missing and extra characters divided by the length of the correct text. It exceeds 100\% when a model writes much more than was asked.

\begin{table}[!htbp]
\centering
\caption{\textbf{Tests used in this report.} The first five are public. The last two are ours or split by us. For MDPBench and SEA-DocBench we use the English and Thai pages selected in the Typhoon report \cite{typhoon2}.}\label{table:bench}
\small
\begin{tabularx}{\linewidth}{@{}>{\raggedright\arraybackslash}p{.27\linewidth}l>{\raggedright\arraybackslash}X>{\raggedright\arraybackslash}p{.27\linewidth}@{}}
\toprule
Test & Language & Size and content & Measure\\
\midrule
ThaiOCRBench \cite{tob} & Thai & 2,808 questions in 13 tasks & Mean of the task scores $\uparrow$\\
MDPBench \cite{mdp} & English, Thai & 320 pages, of which 240 photographs & Parsing score, 0 to 100 $\uparrow$\\
OmniDocBench v1.6 \cite{odb} & English, Chinese & 1,651 pages & Mean of text, table and formula~$\uparrow$\\
olmOCR-bench \cite{olm} & English & 1,403 pages, 7,018 tests & Share of tests passed, mean over 8 categories $\uparrow$\\
SEA-DocBench \cite{sea} & English, Thai & 3,091 pages & Normalised edit distance (NED)~$\downarrow$\\
Handwritten lines \cite{iapp} & Thai & 1,309 lines & Median character error rate $\downarrow$\\
Marked regions & Thai & 600 composed pages & Median character error rate $\downarrow$\\
\bottomrule
\end{tabularx}
\end{table}

\textbf{Baselines.} We ran Typhoon OCR 2 ourselves with the prompts and settings of its authors. For handwritten lines it receives their page prompt, which gives a slightly lower error than our line prompt (15.2\% against 15.5\%). For marked regions every system receives the same request. Below, ``Typhoon'' alone means the 2B model. Our figures for it are close to the published ones on ThaiOCRBench (60.16 against 59.91), OmniDocBench (91.13 against 90.97) and olmOCR-bench (84.8 against 84.7). On MDPBench ours are higher: 82.5 against 80.7 on Thai pages and 81.8 against 78.0 on English pages. The authors of OvisOCR3 report 96.74 for it on OmniDocBench v1.6 \cite{ovis3}, and our run gives 96.04. The published MDPBench scores of Typhoon are means of four runs with another version of vLLM, and ours are single runs. All tables use our own runs, except the upper block of Table~\ref{table:open}.

\textbf{Small images.} Many ThaiOCRBench images are small. We report results on the original images and on images enlarged so that the longer side is at least 1,600 pixels. The authors of Typhoon OCR 2 require this enlargement in their model card \cite{typhooncard} and report 59.9 without it and 62.9 with it, so the enlarged setting is the fair one for their model. On ThaiOCRBench all systems always receive images of the same size. On the page benchmarks each system receives images as its authors prescribe: small pages are enlarged for Typhoon and not for OvisOCR3 and Inthanon OCR. Handwritten lines and marked regions keep their original size for all systems.

\textbf{Uncertainty.} A range in brackets, such as (4.74 to 7.29), is a 95\% confidence interval. Differences are computed before rounding. We call a difference significant if its interval does not contain zero. The intervals are percentile intervals. On ThaiOCRBench and MDPBench, comparisons between systems use 2,000 bootstrap samples, paired between systems. All other intervals use 1,000. For ThaiOCRBench we sample questions within each task. For MDPBench we sample source documents, because each of the 80 documents occurs once in digital form and three times as a photograph. One of them has no score for our model and is left out. The intervals describe the sampling of test items. They do not describe variation between training runs, which we did not measure by repeating a run. The intervals for single tasks are not corrected for the number of tasks. For SEA-DocBench, olmOCR-bench and OmniDocBench we sample pages, and for OmniDocBench we have intervals for the text and the tables but not for the total.

\subsection{Main results}

\begin{table}[!htbp]
\centering
\caption{\textbf{Main results.} Higher is better except for the character error rate (CER). All figures are from our runs. Bold marks the best value in each row, without regard to significance. ``Same table layout'' means that the tables of all systems were rewritten with one tag per line (Section~\ref{sec:layout}). The marked-region test was made by the same program as part of our training data, and Typhoon was not trained for it (Section~\ref{sec:hand}). ``Typhoon 2'' in the tables is short for Typhoon OCR 2.}\label{table:main}
\small
\begin{tabularx}{\linewidth}{@{}>{\raggedright\arraybackslash}Xrrrr@{}}
\toprule
 & OvisOCR3 & Typhoon 2 & Typhoon 2 & Inthanon OCR\\
 & & 0.8B & 2B & \\
\midrule
\multicolumn{5}{@{}l}{\textit{ThaiOCRBench}}\\
\quad Original images & 46.71 & 37.57 & 60.16 & \textbf{65.29}\\
\quad Enlarged images & 49.85 & 41.36 & 63.00 & \textbf{69.02}\\
\quad Enlarged images, same table layout & 51.89 & 41.51 & 64.21 & \textbf{69.05}\\
\quad Handwriting task, enlarged images & 21.96 & 29.43 & 52.35 & \textbf{56.61}\\
\midrule
\multicolumn{5}{@{}l}{\textit{Page parsing}}\\
\quad MDPBench, Thai & 85.9 & 77.6 & 82.5 & \textbf{86.5}\\
\quad MDPBench, English & 83.5 & 80.4 & 81.8 & \textbf{86.6}\\
\quad MDPBench, digital pages & 87.8 & 84.3 & 83.6 & \textbf{90.3}\\
\quad MDPBench, photographs & 83.7 & 77.3 & 81.7 & \textbf{85.5}\\
\quad OmniDocBench & \textbf{96.04} & 89.73 & 91.13 & 95.54\\
\midrule
\multicolumn{5}{@{}l}{\textit{Marked regions}}\\
\quad Median CER (\%) & 146.6 & 100.0 & 41.9 & \textbf{8.0}\\
\bottomrule
\end{tabularx}
\end{table}

Table~\ref{table:main} gives the main results. With the official scorer and enlarged images Inthanon OCR leads Typhoon OCR 2 2B on ThaiOCRBench by 6.03 points (4.74 to 7.29). With original images the lead is 5.14 points (3.90 to 6.41). On the handwriting task (called handwritten content extraction in the benchmark) it leads by 4.3 points, and the interval only just excludes zero (0.2 to 8.2). Typhoon OCR 2 0.8B, which has the size of our model, is about 28 points behind with enlarged images.

\begin{table}[!htbp]
\centering
\caption{\textbf{Against the base model, only ThaiOCRBench is a clear win.} Paired differences, Inthanon OCR minus OvisOCR3, with 95\% intervals, over the items that have a score for both. They can therefore differ slightly from the differences of the published totals. For the error rates a negative value is better. For OmniDocBench we computed intervals for its text and its tables, not for the total.}\label{table:base}
\small
\begin{tabular}{@{}llrl@{}}
\toprule
Test & Measure & Difference & Reading\\
\midrule
\multicolumn{4}{@{}l}{\textit{Thai, our main goal}}\\
ThaiOCRBench, enlarged images & score & 19.17 (17.85 to 20.53) & better\\
\quad same table layout & score & 17.16 (15.84 to 18.42) & better\\
MDPBench, Thai pages & score & 1.0 ($-$3.6 to 5.2) & not clear\\
SEA-DocBench, Thai pages & error & 0.0020 ($-$0.0085 to 0.0126) & not clear\\
\quad text & error & 0.0038 (0.0005 to 0.0079) & worse\\
\quad reading order & error & 0.0045 (0.0004 to 0.0089) & worse\\
\quad tables & error & $-$0.0036 ($-$0.0075 to $-$0.0002) & better\\
\midrule
\multicolumn{4}{@{}l}{\textit{Other languages}}\\
MDPBench, English pages & score & 3.1 ($-$0.4 to 6.7) & not clear\\
SEA-DocBench, all pages & error & 0.0020 ($-$0.0040 to 0.0084) & not clear\\
OmniDocBench, text & error & 0.0046 (0.0016 to 0.0080) & worse\\
OmniDocBench, tables & TEDS & $-$0.0071 ($-$0.0154 to 0.0014) & not clear\\
olmOCR-bench & score & $-$0.70 ($-$2.41 to 0.78) & not clear\\
\bottomrule
\end{tabular}
\end{table}

Table~\ref{table:base} compares the model with its own base model. Our final goal was a clear gain over the base model on the Thai part of three benchmarks. We reached it only on ThaiOCRBench, where all 13 tasks improve, and that gain comes from the first stage: the second did not change the score (Section~\ref{sec:pageparse}). On the Thai pages of MDPBench the final model is ahead by 1.0 point, which is within sampling error. Over both languages, the digital pages of MDPBench alone show a gain that only just excludes zero (2.6, 0.1 to 5.3; Appendix~\ref{app:mdp}). On the Thai pages of SEA-DocBench the two are level: the final model reads tables better and makes more errors in text and reading order. On OmniDocBench it makes slightly more errors in the text.

\subsection{Comparison with other open models}

\begin{table}[!htbp]
\centering
\caption{\textbf{Open models on the five public benchmarks of the Typhoon OCR 2 report.} The upper block repeats the figures published there \cite{typhoon2}. The lower block holds our runs with the same evaluation code. ThaiOCRBench uses original images. A dash marks a model that cannot answer free-form questions. $\dagger$: the scorer omits the formula part for this model, so its NED is not comparable. $\ddagger$: with the layout prompt, which marks headers and footers so that they can be removed (Section~\ref{sec:oldeng}). With the page prompt OvisOCR3 scores 73.4. For our model, scores are given without the formula repair described there.}\label{table:open}
\footnotesize
\setlength{\tabcolsep}{2.4pt}
\begin{tabular}{@{}lrrrrrrrrr@{}}
\toprule
 & Para- & Thai- & \multicolumn{3}{c}{MDPBench $\uparrow$} & \multicolumn{2}{c}{SEA-DocB. $\downarrow$} & olmOCR- & OmniDoc-\\
Model & meters & OCRB. $\uparrow$ & Thai & Eng. & All & Thai & All & bench $\uparrow$ & Bench $\uparrow$\\
\midrule
\multicolumn{10}{@{}l}{\textit{Published by the Typhoon team}}\\
Chandra-OCR-2 \cite{chandra} & 5.3B & 26.41 & 71.1 & 77.3 & 74.2 & 0.109 & 0.114 & 84.4 & 89.65\\
dots.mocr \cite{dots} & 3.0B & 37.94 & 73.6 & 78.7 & 76.2 & 0.114 & 0.114 & 85.2 & 91.09\\
PaddleOCR-VL-1.6 \cite{paddle} & 1.0B & -- & 68.4 & 76.5 & 72.5 & 0.153 & 0.132 & 80.8 & 95.83\\
Infinity-Parser2-Flash \cite{infinity} & 2.2B & 34.98 & 61.0 & 74.4 & 67.8 & 0.127 & 0.127 & 84.4 & 91.03\\
OvisOCR2 \cite{ovis2} & 0.9B & 10.22 & 14.7 & 79.9 & 47.7 & 0.668 & 0.384 & 72.3 & 96.34\\
DeepSeek-OCR-2 \cite{deepseek} & 3.4B & 10.10 & 40.7 & 56.9 & 48.9 & 0.144 & 0.136 & 78.2 & 90.05\\
Nemotron 3.5 Parse \cite{nemotron} & 0.6B & -- & 75.9 & 73.6 & 74.7 & 0.075$^\dagger$ & 0.105$^\dagger$ & 62.7 & 80.13\\
OpenThai2.0-OCR-Markdown \cite{openthai} & 0.6B & -- & 69.7 & 67.5 & 68.6 & 0.326 & 0.334 & 51.2 & 62.02\\
OpenThai2.1-OCR-Markdown \cite{openthai21} & 0.6B & -- & 76.3 & 74.2 & 75.2 & 0.131 & 0.127 & 73.1 & 79.16\\
Typhoon OCR 1.5 \cite{typhoon1} & 2.1B & 40.45 & 68.9 & 63.1 & 66.0 & 0.141 & 0.173 & 62.0 & 70.97\\
Typhoon OCR 2 0.8B & 0.9B & 36.43 & 76.8 & 76.8 & 76.8 & 0.100 & 0.108 & 81.7 & 89.37\\
Typhoon OCR 2 2B & 2.2B & 59.91 & 80.7 & 78.0 & 79.3 & 0.106 & 0.115 & 84.7 & 90.97\\
\midrule
\multicolumn{10}{@{}l}{\textit{Our runs}}\\
OvisOCR3 \cite{ovis3} & 0.9B & 46.71 & 85.9 & 83.5 & 84.7 & 0.083 & 0.089 & 83.8$^\ddagger$ & 96.04\\
Typhoon OCR 2 0.8B & 0.9B & 37.57 & 77.6 & 80.4 & 79.0 & 0.105 & 0.110 & 81.9 & 89.73\\
Typhoon OCR 2 2B & 2.2B & 60.16 & 82.5 & 81.8 & 82.1 & 0.109 & 0.117 & 84.8 & 91.13\\
Inthanon OCR & 0.9B & 65.29 & 86.5 & 86.6 & 86.6 & 0.086 & 0.092 & 83.2$^\ddagger$ & 95.54\\
\bottomrule
\end{tabular}
\end{table}

Table~\ref{table:open} sets Inthanon OCR beside the open models that the Typhoon team evaluated. Inthanon OCR has the highest ThaiOCRBench score in the table, though not the highest known: the benchmark paper gives 77.7 to Gemini 2.5 Pro \cite{tob} (Table~\ref{table:tobpaper}). It also has the highest MDPBench score, but its lead over OvisOCR3 is within sampling error. Five of the other models score higher on olmOCR-bench and three on OmniDocBench, and OvisOCR3 is among them in both cases. On MDPBench the two blocks should be compared with care, because our runs of Typhoon OCR 2 2B are up to 3.8 points higher than the published ones. There, only differences clearly larger than that mean anything. On the other benchmarks our runs are close to the published ones. Most of the strength in page parsing comes from the base model: OvisOCR3 already scores 84.7 on MDPBench and has the lowest error of our runs on SEA-DocBench (0.089, against 0.092 for Inthanon OCR). On SEA-DocBench Inthanon OCR is ahead of Typhoon OCR 2 2B on Thai (0.086 against 0.109) and on all pages (0.092 against 0.117). The paired differences are $-$0.023 ($-$0.051 to $-$0.001) and $-$0.023 ($-$0.038 to $-$0.011).

\begin{table}[!htbp]
\centering
\caption{\textbf{ThaiOCRBench with the models of the benchmark paper.} The five columns on the left repeat the figures published there \cite{tob}, times 100. The four on the right are our runs with the same questions, the same scorer and the original image sizes. Bold marks the best open model in each row, without regard to significance.}\label{table:tobpaper}
\footnotesize
\setlength{\tabcolsep}{3.2pt}
\begin{tabular}{@{}lrrrrrrrrr@{}}
\toprule
 & \multicolumn{3}{c}{Closed models \cite{tob}} & \multicolumn{2}{c}{Qwen2.5-VL \cite{tob}} & \multicolumn{4}{c}{Our runs}\\
\cmidrule(lr){2-4}\cmidrule(lr){5-6}\cmidrule(l){7-10}
 & Gemini & & Claude & & & Ovis- & Typhoon 2 & Typhoon 2 & Inthanon\\
Task & 2.5 Pro & GPT-4o & Sonnet 4 & 72B & 3B & OCR3 & 0.8B & 2B & OCR\\
\midrule
Chart parsing & 81.2 & 76.6 & 81.7 & \textbf{80.1} & 65.0 & 55.3 & 64.0 & 74.7 & 77.0\\
Cognition VQA & 87.2 & 79.6 & 65.7 & \textbf{74.6} & 53.2 & 54.8 & 49.4 & 69.0 & 68.5\\
Diagram VQA & 76.6 & 56.2 & 37.9 & \textbf{51.9} & 30.8 & 34.9 & 24.0 & 49.4 & 46.9\\
Document classification & 94.3 & 97.3 & 87.9 & 91.4 & 82.1 & 79.2 & 38.5 & \textbf{93.2} & 86.7\\
Document parsing & 58.7 & 51.5 & 54.3 & 45.4 & 33.8 & 25.7 & 35.6 & 39.9 & \textbf{54.6}\\
Fine-grained text recognition & 49.9 & 25.4 & 21.4 & 14.7 & 13.0 & 47.4 & 41.0 & 55.6 & \textbf{62.9}\\
Full-page OCR & 89.7 & 61.0 & 66.1 & 72.0 & 43.0 & 78.5 & 51.6 & 80.4 & \textbf{82.1}\\
Handwritten content extraction & 71.4 & 48.9 & 30.1 & 39.3 & 21.0 & 20.7 & 27.6 & 48.9 & \textbf{52.5}\\
Infographics & 89.8 & 79.1 & 61.3 & \textbf{78.2} & 55.0 & 54.0 & 37.9 & 67.0 & 65.3\\
Key information extraction & 65.8 & 54.6 & 45.2 & \textbf{49.7} & 28.4 & 16.6 & 7.5 & 21.3 & 35.6\\
Key information mapping & 86.3 & 73.4 & 67.5 & \textbf{71.9} & 48.1 & 44.9 & 8.1 & 55.5 & 71.0\\
Table parsing & 68.6 & 57.1 & 65.0 & 54.9 & 43.1 & 43.3 & 58.8 & 56.8 & \textbf{68.8}\\
Text recognition & 91.0 & 77.8 & 68.6 & 74.9 & 47.5 & 51.9 & 44.6 & 70.5 & \textbf{76.9}\\
\midrule
Mean of 13 tasks & 77.7 & 64.5 & 57.9 & 61.5 & 43.4 & 46.7 & 37.6 & 60.2 & \textbf{65.3}\\
\bottomrule
\end{tabular}
\end{table}

The benchmark paper tested general vision-language models and no Typhoon OCR model, so Table~\ref{table:tobpaper} puts both groups side by side. Inthanon OCR scores 65.3, above all 19 open models of that paper. The best of them, Qwen2.5-VL 72B, scores 61.5. Its answers are public, which allows a comparison question by question: the lead is 3.8 points (2.6 to 5.1), and writing the tables of both with one tag per line does not change it. Typhoon OCR 2 2B is 1.3 points below Qwen2.5-VL 72B ($-$2.6 to $-$0.1), and level with it when the tables have the same layout ($-$0.2, $-$1.5 to 0.9). The mean of Inthanon OCR is close to that of GPT-4o (64.5), and Gemini 2.5 Pro is 12 points ahead.

The lead over Qwen2.5-VL 72B comes from one task. In fine-grained text recognition the question gives the box as coordinates, and the open models of that paper score low on it (Qwen2.5-VL 72B 14.7, Inthanon OCR 62.9). On the other twelve tasks together the two are level (0.1, $-$1.2 to 1.4). Among them, Inthanon OCR is ahead in full-page OCR, handwriting, table parsing and document parsing. The larger model is ahead in charts, questions about images and infographics, and the extraction of key information. We used this benchmark during development and the authors of the other models may not have, which favours our model (Section~\ref{sec:limits}).

\subsection{Differences by task}

\begin{figure}[!htbp]
\centering
\includegraphics[width=.94\linewidth]{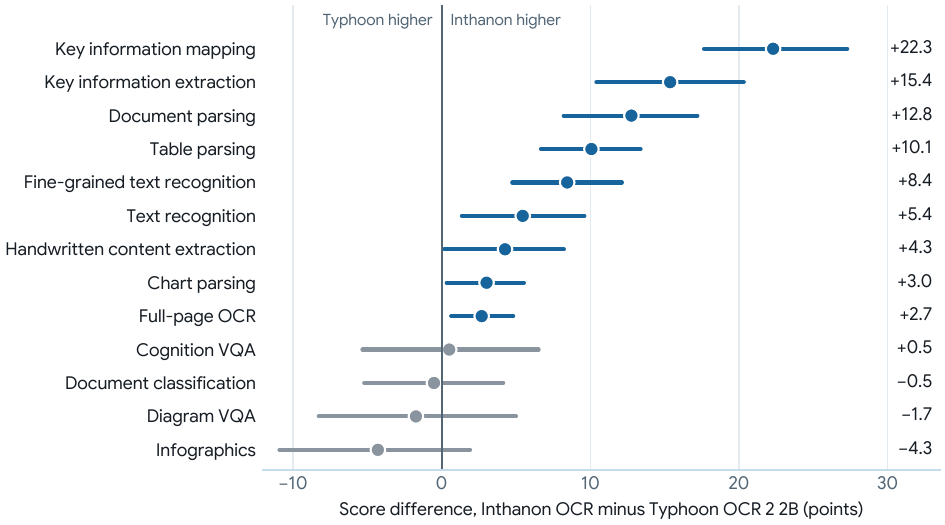}
\caption{\textbf{Inthanon OCR is clearly ahead on nine of 13 tasks.} Difference between Inthanon OCR and Typhoon OCR 2 2B on the 13 tasks of ThaiOCRBench with the official scorer and enlarged images. Bars are 95\% bootstrap intervals. Blue marks intervals that exclude zero and grey those that include it. With the same table layout, the lead in document parsing becomes a deficit of 2.6 points (Table~\ref{table:layout}).}\label{figure:tasks}
\end{figure}

Fig.~\ref{figure:tasks} shows the difference for each task, and Appendix~\ref{app:tasks} explains the tasks and gives the scores. Inthanon OCR is ahead on nine tasks with intervals above zero: key information mapping and extraction, document parsing, table parsing, fine-grained text recognition (reading the text inside a given box), text recognition, handwriting, chart parsing and full-page OCR. For handwriting and chart parsing the interval only just excludes zero. With the original images these two and full-page OCR are no longer clear, and Typhoon is clearly ahead in document classification (6.4 points, 1.3 to 11.5). On the other four the intervals include zero, and Typhoon has the higher score on three of them: infographics ($-$4.3), diagrams ($-$1.7) and document classification ($-$0.5).

Three of the leads need a comment. The advantage of 12.8 points in document parsing does not reflect better reading, as the next section shows. The leads of 22.3 and 15.4 points in the two key information tasks follow training questions that we wrote in the style of the benchmark. We cannot separate learning the task from learning the phrasing. Without these two tasks the mean difference on the remaining eleven is 3.7 points (2.2 to 5.1), and 2.3 points with the same table layout, for which we have no interval.

\subsection{The effect of table layout}\label{sec:layout}

The scorer for document parsing turns each document into a tree with one node per line. It compares the shape of the trees but not the text: any two non-empty lines count as equal. A table written on one line is one node, whereas the same table with one tag per line (each cell, with its opening and closing tag, on a line of its own), as in the reference, is many nodes. A correct table on one line therefore gets a low score (Fig.~\ref{figure:t1}). We discovered this when we rewrote the tables in the answers of run 8 without changing any content: its score on this task rose from 27.5 to 55.8 with enlarged images. From run 9 on, the training labels place one tag on each line.

Typhoon OCR 2 2B was not trained for this convention. To compare the systems fairly we applied the same rewriting to the tables in the answers of both and scored them again. The rewriting changed 103 of Typhoon's 211 answers and 12 of ours.

\begin{table}[!htbp]
\centering
\caption{\textbf{A fifth of the lead on ThaiOCRBench is table layout.} Scores before and after the tables of both systems are written with one tag per line. Differences are Inthanon OCR minus Typhoon OCR 2 2B, with 95\% intervals.}\label{table:layout}
\small
\begin{tabular}{@{}lrrr@{}}
\toprule
 & Inthanon OCR & Typhoon 2 2B & Difference\\
\midrule
\multicolumn{4}{@{}l}{\textit{Enlarged images}}\\
Document parsing, original table layout & 54.23 & 41.46 & 12.76 (8.2 to 17.2)\\
Document parsing, same table layout & 54.58 & 57.21 & $-$2.64 ($-$4.8 to $-$0.7)\\
Mean of 13 tasks, original table layout & 69.02 & 63.00 & 6.03 (4.74 to 7.29)\\
Mean of 13 tasks, same table layout & 69.05 & 64.21 & 4.84 (3.62 to 6.05)\\
\midrule
\multicolumn{4}{@{}l}{\textit{Original images}}\\
Mean of 13 tasks, original table layout & 65.29 & 60.16 & 5.14 (3.90 to 6.41)\\
Mean of 13 tasks, same table layout & 65.29 & 61.22 & 4.07 (2.87 to 5.26)\\
\bottomrule
\end{tabular}
\end{table}

With equal layout Typhoon is ahead in document parsing, and the overall lead of Inthanon OCR falls to 4.84 points but remains significant (Table~\ref{table:layout}). The layout effect does not apply to the separate table parsing task, whose scorer removes line breaks first.

\subsection{Page parsing}\label{sec:pageparse}

\begin{figure}[!htbp]
\centering
\includegraphics[width=.94\linewidth]{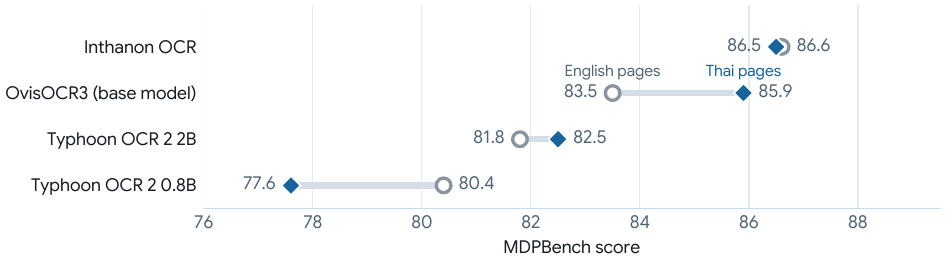}
\caption{\textbf{MDPBench scores by language.} MDPBench scores on 160 English and 160 Thai pages, three quarters of which are photographs. Single runs.}\label{figure:mdp}
\end{figure}

On MDPBench (Fig.~\ref{figure:mdp}) Inthanon OCR leads Typhoon OCR 2 2B by 4.3 points (1.4 to 7.0), counted over the pages on which both systems have a score. The lead is significant on English pages, on digital pages and on photographs. On Thai pages it is 3.8 points and the interval just includes zero ($-$0.3 to 7.9; Appendix~\ref{app:mdp}). For one Thai document the scorer adds entries that hold only formulas, two for our model and two for Typhoon. They are part of the totals for Thai and for all pages in Table~\ref{table:main} and not of the paired differences. On OmniDocBench Inthanon OCR leads by 4.4 points, for which we have no interval. Appendix~\ref{app:examples} shows three pages with the output of the systems, and Appendix~\ref{app:tobex} shows questions of ThaiOCRBench.

The credit belongs largely to the base model. OvisOCR3 already exceeds Typhoon OCR 2 2B on both tests, and Table~\ref{table:base} shows no clear gain over it on either test as a whole. Compared with \(\theta_0\), the second stage gave one clear gain, on the English pages of MDPBench (4.0, 0.7 to 8.2), and none on the Thai pages (0.1, $-$4.1 to 3.1). The other page scores moved slightly in the right direction, but we have no intervals for these changes: OmniDocBench from 95.24 to 95.54, olmOCR-bench from 82.9 to 83.2, and the error on SEA-DocBench from 0.095 to 0.092. ThaiOCRBench did not change ($-$0.09, $-$0.64 to 0.47).

\textbf{Repetition.} We apply the three rules of the Typhoon OCR 2 report for detecting a repetition loop, in which a model writes the same text again and again. The evaluation code cuts repeated endings before scoring. After this step 1 of 320 pages loops for Inthanon OCR, 2 for OvisOCR3, 3 for Typhoon OCR 2 2B and 6 for Typhoon OCR 2 0.8B. Before it the counts are 7, 19, 18 and 24 in the same order, so the first figures hide part of the problem. For \(\theta_0\) they were 3 after and 18 before. Dense newspaper pages account for most of them in every system.

\subsection{Handwriting and marked regions}\label{sec:hand}

\begin{table}[!htbp]
\centering
\caption{\textbf{Handwritten lines and marked regions.} Character error rate (CER) in percent, with 95\% intervals for the median. The pooled rate divides all errors by all characters, so it also shows pages that fail badly. Both tests are easier for our model than for Typhoon, so the gaps look larger than they should. The text gives the reasons.}\label{table:hand}
\small
\begin{tabular}{@{}lrrrrr@{}}
\toprule
 & & \multicolumn{2}{c}{Median CER} & \multicolumn{2}{c}{Pooled CER}\\
Test & Items & Typhoon 2 2B & Inthanon OCR & Typhoon & Inthanon\\
\midrule
iApp lines, sentences not in training & 1,309 & 15.2 (14.3 to 16.8) & 2.1 (1.9 to 2.3) & 21.7 & 6.2\\
Marked regions on composed pages & 600 & 41.9 (38.6 to 44.7) & 8.0 (7.0 to 9.2) & 70.3 & 13.7\\
\bottomrule
\end{tabular}
\end{table}

Table~\ref{table:hand} gives error rates on lines and marked regions. The median hides failures: for Inthanon OCR 2.0\% of the lines have an error rate of 50\% or more, and the pooled rate is 6.2\%. For \(\theta_0\), before the second stage, these figures were 4.4\% and 7.9\%. The line test gives our model an advantage. The test sentences do not occur in its training data, but the writers may, since the corpus does not identify them. We trained on 10,905 lines of the same corpus with a request for exactly this task. Typhoon OCR was trained on a sample of the same corpus \cite{typhoon1}, and Typhoon OCR 2 reuses part of that data \cite{typhoon2}, so Typhoon OCR 2 may even have seen some of the test lines. The ThaiOCRBench handwriting task, on which the lead is only 4.3 points, is the better guide to unfamiliar handwriting.

The marked-region test contains 600 pages composed from the same held-out lines, taken from two public copies of the corpus \cite{iapp,bypkt}, with one to three lines marked by a hand-drawn loop, a box or a highlighter. A value above 100\%, as for OvisOCR3 in Table~\ref{table:main}, means that the model reads the whole page. The test was generated by the same program as our training data, and Typhoon was not trained for the task. It shows that the skill can be learned from synthetic pages, not that one system is better on real ones.

\subsection{Classical OCR engines}\label{sec:classical}

Printed Thai can also be read by pipelines that find text lines and recognise them one by one. They are small, run on a CPU and accept no request. We therefore compare them only on tasks that ask for the text of an image or a page. We ran three engines with the default settings of their authors: Tesseract 5 \cite{tesseract} with Thai and English data, OpenThai-OCR-Text 2.2 \cite{openthaitext} with 2.0M parameters, and AksonOCR-Lite 1.0 \cite{akson} with 81M. Our runs of AksonOCR-Lite reproduce the figures of its author to within 0.2 points on MDPBench and on document parsing.

\begin{table}[!htbp]
\centering
\caption{\textbf{Reading tasks, with classical engines.} ThaiOCRBench images are enlarged for all systems, which changes the scores of the classical engines by less than 2 points. For MDPBench, AksonOCR-Lite is shown without and with its option to flatten photographed pages. Lines are the iApp lines of Table~\ref{table:hand}, and our model was trained on other sentences of the same corpus. The first four rows are ThaiOCRBench tasks. $\ast$: 57.2 with the same table layout. A dash marks a test we did not score.}\label{table:classical}
\footnotesize
\setlength{\tabcolsep}{4pt}
\begin{tabular}{@{}lrrrrr@{}}
\toprule
 & Tesseract & OpenThai- & AksonOCR- & Typhoon 2 & Inthanon\\
 & 5 & OCR-Text & Lite & 2B & OCR\\
\midrule
Full-page OCR $\uparrow$ & 63.5 & 81.8 & 84.4 & 85.4 & \textbf{88.0}\\
Document parsing $\uparrow$ & 38.7 & 42.4 & \textbf{63.9} & 41.5$^\ast$ & 54.2\\
Text recognition $\uparrow$ & 27.3 & 53.3 & 62.4 & 73.1 & \textbf{78.5}\\
Handwritten content extraction $\uparrow$ & 6.7 & 10.7 & 31.1 & 52.4 & \textbf{56.6}\\
\midrule
MDPBench, Thai $\uparrow$ & -- & -- & 79.5 / 85.4 & 82.5 & \textbf{86.5}\\
\midrule
Handwritten lines, median CER (\%) $\downarrow$ & 71.8 & 96.9 & 45.3 & 15.2 & \textbf{2.1}\\
\bottomrule
\end{tabular}
\end{table}

AksonOCR-Lite is the best system in Table~\ref{table:classical} for document parsing, 9.7 points ahead of Inthanon OCR (7.3 to 12.2). Table layout does not explain this gap, since both systems almost always write one tag per line. On full pages Inthanon OCR leads by 3.6 points (1.8 to 5.2). On the Thai part of MDPBench the two cannot be separated once AksonOCR-Lite flattens the page: the difference is 1.5 points ($-$4.1 to 6.6). AksonOCR-Lite cannot read formulas, so the scorer ignores formulas for it. If formulas are left out for both, the difference is 2.9 points ($-$2.3 to 8.1).

The engines fall behind on text recognition, where many images are photographs with little text, and on handwriting, for which their authors say they were not built. Part of the gap on these two tasks has another reason. Some questions ask for one part of an image, and an engine that takes no request returns everything. The line test is free of this effect.

For clean printed documents on a CPU, AksonOCR-Lite is therefore a serious alternative. It had the best score for document structure. Of the systems we tested, only the vision-language models read handwriting well, and only they accept a request about a mark or a question.

\subsection{Speed and memory}\label{sec:speed}

\begin{table}[!htbp]
\centering
\caption{\textbf{Cost of reading a page.} Full-page images of ThaiOCRBench with a longer side of at least 1,600 pixels, on one NVIDIA B200 with vLLM 0.34 and default settings. One at a time: 40 pages. In parallel: 110 other pages with 32 requests at the same time. Measured with \(\theta_0\), which has the same architecture and size as the final model.}\label{table:speed}
\small
\begin{tabular}{@{}lrrr@{}}
\toprule
 & Inthanon OCR & Typhoon 2 2B & Typhoon 2 0.8B\\
\midrule
Memory for the weights (GiB) & \textbf{1.63} & 4.18 & \textbf{1.63}\\
Median time per page, one at a time (s) & \textbf{1.73} & 2.23 & 1.91\\
Pages per minute, in parallel & \textbf{282} & 248 & 211\\
Mean answer length (tokens) & 455 & 517 & 844\\
\bottomrule
\end{tabular}
\end{table}

Table~\ref{table:speed} compares the cost. Inthanon OCR needs 39\% of the memory of Typhoon OCR 2 2B for its weights and is 1.3 times as fast on single pages. In parallel the gain is only 14\%, partly because our model turns an image into more input tokens. Each figure comes from one run on a machine that was also scoring other results, so small differences should not be interpreted.

\section{What we learned from training}\label{sec:lessons}

This section gives our reading of what each change to the data did. Several runs changed more than one thing and each was trained once, so these are observations and not controlled experiments. The first five parts concern the supervised stage and the last one the reinforcement learning. Each of runs 1 to 10 starts again from OvisOCR3, with the data of the run before, the main change listed in Appendix~\ref{app:runs} and some smaller ones. Fig.~\ref{figure:history} shows the scores. Runs 0 to 3 were tested only on original images, so Sections~\ref{sec:forget} and~\ref{sec:wording} give scores on original images. The other sections give scores on enlarged images.

\begin{figure}[!htbp]
\centering
\includegraphics[width=.94\linewidth]{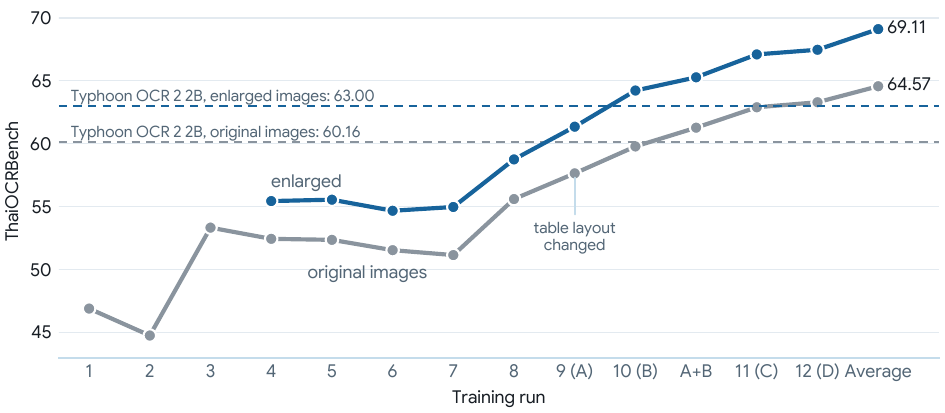}
\caption{\textbf{Twelve runs and their averages.} ThaiOCRBench with the official scorer. Runs 1 to 10 are fresh fine-tunings of OvisOCR3 that differ in data. Runs 11 and 12 continue from the average A+B. Dashed lines are Typhoon OCR 2 2B. Part of the rise at run 9 is the change of table layout. The last point is \(\theta_0\), before the second stage. Appendix~\ref{app:runs} lists the changes and the scores.}\label{figure:history}
\end{figure}

\subsection{Page replay and synthetic pages together undid the forgetting}\label{sec:forget}

Before the twelve runs we trained on handwritten lines alone (run 0). This gave a median CER of 2.7\% on held-out lines but reduced ThaiOCRBench from 46.71 to 16.37 and the Thai part of MDPBench from 85.9 to 43.9. The model had learned to answer every image with one line of text. Run 1 added pages labelled by the base model, together with synthetic lines and pages. Both scores returned to the level of the base model (46.91 and 85.2), and the median CER on lines was 3.0\%, close to the 2.7\% of run 0. We cannot say how much each of the two additions contributed. The replayed labels contain the errors of the base model. That is acceptable for their purpose, which is to keep its behaviour and not to improve it.

\subsection{New data help when they practise a missing skill}

Fine-grained text recognition, which asks for the text inside given coordinates, rose from 41.4 in run 9 to 68.6 in run 10, when we added examples of exactly this task. Part of this rise is recovery, since run 8 had 52.4. In run 8 we added synthetic infographics and diagrams and public visual questions, and removed the document-type questions that did harm (Section~\ref{sec:distract}). Together these changes raised the mean of 13 tasks by 3.8 points.

\subsection{The wording of requests can teach the wrong habit}\label{sec:wording}

Run 2 added 26,000 synthetic questions on charts, menus, forms, receipts and document types. Scores on charts and key information rose, but document classification did not improve (62.6 to 59.1), table parsing fell from 51.9 to 9.6 and text recognition from 67.6 to 52.8. The wrong answers showed two reasons. In the training data all questions with long instructions had answers in JSON, so the model answered requests for an HTML table in JSON. A closing sentence that asks for a concise answer appeared only with short answers, so the model stopped after the first line of a text whenever it saw that sentence. Run 3 used the same closing sentence with long answers and added requests for tables in several formats, and the mean rose from 44.8 to 53.3.

\subsection{Wrong options in a question also teach}\label{sec:distract}

The document-type questions of run 6 offered some type names that were never the right answer. The model learned to avoid those names, and the classification score fell from 72 to 54. We removed the set in run 8, after which nothing in the data trained this task, and the average A+B scored 75.6. Run 11 brought in a corrected set, in which every name offered is also the right answer about equally often, and the score rose to 86.5.

\subsection{Averages beat their components}

The average of runs A and B scores 65.28 where the two runs score 61.36 and 64.23. Runs C and D, which continue from it, gain on the tasks they add but lose on others: infographics fall from 68.4 to 62.2 and 61.2, and the median error on marked regions rises from 8.5\% to 10.3\% and 9.6\%. Averaging C and D with A+B, the model they both started from, keeps most of the gains and recovers most of the losses. The result scores 69.11, which is 1.65 points above run D (0.98 to 2.32), with 66.0 on infographics and an error of 8.2\% on marked regions. This is \(\theta_0\), from which the second stage starts. Not every mixture works. Taking the vision encoder from A+B and the language model from D, or the reverse, gave no gain or a loss, and moving the weights beyond run D, in the direction from A+B to D, lowered the score (Appendix~\ref{app:dev}).

\Needspace{8\baselineskip}
\subsection{A reward teaches what it does not punish}\label{sec:rllesson}

One round that we dropped raised the table score on our own real tables from 0.8711 to 0.8805 and passed every test we had at the time. On OmniDocBench the same model fell from 95.62 to 94.41. It wrote 924 tables where the model before it wrote 766. OvisOCR3 writes 715, and the reference has 665. Every page prompt of that round contained a table, the reward let one extra table pass without cost, and our own test pages for tables all had tables too, so neither the reward nor the tests could show the problem.

We then charged for every extra table and added pages without tables. In the next round the average of two runs went too far the other way: it wrote 694 tables and left out tables on newspaper pages. Taking half of the change, and adding a test for missed tables, gave \(\theta_2\). The lesson for us is that the tests must cover pages on which the trained skill is not wanted.

\section{Weak points of Inthanon OCR}\label{sec:worse}

\subsection{Error analysis}\label{sec:errors}

Question by question, Inthanon OCR scores more than 5 points higher than Typhoon OCR 2 2B on 34\% of ThaiOCRBench and more than 5 points lower on 16\%. On the remaining half the two are within 5 points. Appendix~\ref{app:errors} gives the shares by task. Images whose longer side is below 500 pixels are the hardest for both (57.0 for Inthanon OCR and 46.3 for Typhoon, Table~\ref{table:size}), and our lead is larger on images below 1,000 pixels than above. We read the wrong answers and found three kinds of error.

\textbf{Too much text.} Asked for one part of an image, the model sometimes transcribes the rest as well (Fig.~\ref{figure:t5}). On the text recognition task 31 of its 333 answers are more than twice as long as the reference, not counting spaces, against 7 for Typhoon.

\textbf{Too little text.} Typhoon errs in the other direction: 47 of its answers to the same task are shorter than half the reference and score 0, against 11 for Inthanon OCR. When a page consists of a flow chart, however, Inthanon OCR can treat it as a picture and return only the page number and the caption (Fig.~\ref{figure:t6}).

\textbf{Values with extras.} In key information extraction it may add the percentage to an amount, as in ``27 g (42\%)'', where the reference has the amount alone. The scorer then gives no credit.

\subsection{Infographics and diagrams}

Inthanon OCR scores 65.2 on infographics against 69.5 for Typhoon OCR 2 2B ($-$10.9 to 1.9 points for the difference) and 50.5 on diagrams against 52.2 ($-$8.3 to 5.0). The intervals are wide, and the data do not show which system is better. These tasks ask for reasoning over a whole picture, and our synthetic Thai examples did not give a lead on them.

\subsection{Document types outside the training data}

Document classification was the task on which A+B was furthest behind Typhoon, by 17.5 points. We examined the 60 answers without full marks before designing the data of runs C and D. At least 18 concerned Thai official documents, which did not occur in the training data, and in 27 cases the base model had been right, a sign of forgetting. After the additions the two systems are level with enlarged images (92.6 against 93.1). With the original images Typhoon is still ahead (93.2 against 86.7, Table~\ref{table:tobpaper}). On 96 questions about eight held-out forms Inthanon OCR answers 96.9\% correctly and Typhoon OCR 2 2B 67.7\%, but these forms are of the same kinds as those in training, and most are English versions. We could not find usable blank templates for land deeds, driving licences or passports, and expect the model to be weaker on them.

\subsection{Old documents in English}\label{sec:oldeng}

\begin{table}[!htbp]
\centering
\caption{\textbf{olmOCR-bench separates layout conventions from reading.} Percentage of tests passed in each category, English. ``Overall'' is the mean of the categories. The layout prompt asks for element categories, and headers and footers are removed afterwards, as Typhoon does. We did not run the final model with the usual page prompt. ``Baseline'' checks that a page gives any sensible text at all. Bold marks the best of the three columns on the right.}\label{table:olm}
\small
\setlength{\tabcolsep}{4.5pt}
\begin{tabular}{@{}lrrrrr@{}}
\toprule
 & Average A+B & Average A+B & OvisOCR3 & Inthanon OCR & Typhoon 2 2B\\
Category & page prompt & layout prompt & layout prompt & layout prompt & layout prompt\\
\midrule
Mathematics from arXiv & 88.6 & 88.9 & \textbf{89.5} & 88.9 & 86.6\\
Multiple columns & 86.3 & 84.5 & \textbf{85.1} & \textbf{85.1} & 82.1\\
Long and tiny text & 91.9 & 91.9 & 93.0 & \textbf{93.4} & 91.9\\
Tables & 84.9 & 87.6 & \textbf{89.7} & 88.3 & 85.7\\
Baseline & 99.6 & 99.2 & 99.6 & 99.6 & \textbf{99.9}\\
Mathematics in old scans & 79.3 & 75.3 & 79.5 & 75.5 & \textbf{86.9}\\
Old scans & 32.1 & 38.8 & 40.7 & 42.8 & \textbf{50.4}\\
Headers and footers & 20.4 & 92.6 & 93.6 & 92.1 & \textbf{94.6}\\
\midrule
Overall & 72.9 & 82.4 & 83.8 & 83.2 & \textbf{84.8}\\
Overall without headers and footers & 80.4 & 80.9 & 82.4 & 81.9 & \textbf{83.4}\\
\bottomrule
\end{tabular}
\end{table}

With our usual page prompt, A+B scored 72.9 on olmOCR-bench, far behind Typhoon at 84.8 (Table~\ref{table:olm}). There were two causes. The first was headers and footers. The benchmark wants them left out, whereas our page prompt asks for all text on the page. Typhoon labels them in its output, and its published code then removes them. Our model can do the same with the layout prompt of OvisOCR3 (Appendix~\ref{app:prompts}), which raised A+B to 82.4. The final model reaches 83.2, 1.6 points behind Typhoon. Its base model scores 83.8 with the same prompt. Over the seven categories other than the baseline check, the mean difference to the base model is $-$0.70 points ($-$2.41 to 0.78, pages sampled within each category), so the two cannot be separated, in the mean or in any single category. We switched prompts after seeing the low score for headers and footers. The other page benchmarks use the page prompt. As a check outside the benchmark, we tried both prompts on 200 pages of the school archive. The layout prompt reduced the share of headers and footers that remain in the output from 89.9\% to 7.8\% and kept 95.0\% of the body blocks, against 95.6\% with the page prompt.

The second cause is old scans, both text and mathematics, which explain most of the remaining gap. Many are handwritten English letters from the nineteenth century. With the layout prompt OvisOCR3 passes 40.7\% of the tests in this category and the average A+B 38.8\%, so the weakness comes from the base model and is not mainly forgetting. For run D we added 6,282 pages of old letters and 546 pages of old mathematics books with public transcripts (Table~\ref{table:data}), all with the page prompt. In the second stage, run E also used the layout prompt, which the test uses (Section~\ref{sec:repair}). The final model passes 42.8\% of the tests on old scans, 4.0 points more than A+B and 7.6 fewer than Typhoon. On mathematics in old scans it is at the level of A+B (75.5\% against 75.3\%) and 11.4 points behind Typhoon. Over the whole of olmOCR-bench it is ahead of Typhoon in four of the eight categories. In our columns with the layout prompt, one kind of formula error is left as it is: an \texttt{\&} inside a text command, which is not valid LaTeX. We found it by reading test output. Correcting it automatically would raise the final model to 79.9 on mathematics in old scans and 83.8 overall, and would change nothing for Typhoon or OvisOCR3. The whole gain comes from 20 tests on two pages, and we do not count it.

\Needspace{12\baselineskip}
\section{Limitations and conclusion}\label{sec:limits}

\subsection{Limitations}

\textbf{We used the main benchmark during development.} We trained twelve versions, scored each of them on ThaiOCRBench, studied the wrong answers, made data for the weakest tasks, and chose the first-stage average \(\theta_0\) by the same score. We did not use any image or any pair of question and answer from the benchmark on purpose, and our checks of the images found none, but many training requests copy the wording of its questions (Section~\ref{sec:overlap}). For both reasons the model is tuned towards this benchmark, and its score on a new benchmark of the same kind may be lower. The other benchmarks also had an influence. The low score on olmOCR-bench led us to add old documents in English in run D and to change the prompt for that test (Section~\ref{sec:oldeng}). In the second stage we scored intermediate models on all five benchmarks between rounds and changed the reward and the data as a result, and one of our own tests was added because of such a result (Section~\ref{sec:choice}).

\textbf{We have not tested full pages of student handwriting.} Reading such pages is the main purpose of the model, but we know of no public Thai test for it and have not finished our own. We can report only two results: single handwritten lines, and the handwriting task of ThaiOCRBench, where the lead over Typhoon is small and the interval only just excludes zero. The training data has a similar gap. The only real Thai handwriting with labels typed by people is the iApp corpus, which consists of single lines. The school documents do contain full pages of handwritten notes, but their labels were written by OvisOCR3, which often misreads Thai handwriting. They help the model to keep what it could already do, but we do not expect them to improve its reading of handwriting. The results on printed pages should therefore not be taken as evidence for handwritten ones.

\textbf{Thai notes and academic papers are missing from the training data.} The new Thai pages are printed books. SEA-DocBench also contains notes and academic text, and on its Thai pages the final model still makes more errors in the text than its base model.

\textbf{Scores depend on layout as well as reading.} A model can read a table correctly and still lose points because it breaks the lines differently from the reference answer. Section~\ref{sec:layout} measures this for document parsing, where it turns a lead of 12.8 points into a deficit of 2.6. Table parsing is not affected, because its scorer removes line breaks. We did not check the other eleven tasks, where similar effects may favour either system.

\textbf{We did not repeat the whole training.} We did not repeat the supervised runs with other random seeds. The last two rounds of reinforcement learning have two seeds each, but the chain as a whole was run once, and three further rounds were tried and dropped. Even tasks that we did not try to change can move by several points: chart parsing is 78.4 for A+B and 73.0 for run C (Table~\ref{table:tasks}). Small differences between runs may therefore be chance.

\textbf{The training data contains some personal data.} An automatic search of the 7,916 labelled school pages, of which 7,486 were used in training, found names, mobile numbers, e-mail addresses or identity numbers on 107 pages (1.4\%). The true share is higher, because the search misses some forms. A broader search flagged 582 pages (7.4\%), some of them wrongly. To see whether the model remembers such details, we gave it a blank image and the text that comes before each one, and let it continue. Over 1,814 items the final model gave the right continuation 41 times. OvisOCR3, which has never seen these pages, did so 43 times. We therefore see no sign that the model has memorised personal data, but the test cannot rule it out. Appendix~\ref{app:recall} gives the details.

\textbf{The weights are public, but part of the data is not.} The weights are published under the licence CC BY-NC-SA 4.0 at \url{https://huggingface.co/Mahasamut-Lab/inthanon-ocr-th}. Commercial use is excluded because InfographicVQA is for research only, and the share-alike condition comes from the accounting documents and Wikisource. The school documents are a private data set, used with the permission of the owner of the archive and not for redistribution. This is the permission of the owner, not of each person named in the documents. On 53 of the pages there is a copyright notice of someone else. The book pages from Wikisource are under CC BY-SA 4.0, the tables from PubMed Central under CC BY or CC0, and the pages from MonkeyDoc under Apache 2.0 according to its data card. The typed mathematics problems come from our own earlier research and were set by the organisers of the competitions. We release none of these data, and the licence of the weights does not cover them. The training code, the programs that generate data and the generated data are not released with this version.

\textbf{The classical engines were not tuned.} We ran them with their default settings and did not measure their speed under controlled conditions.

\subsection{Intended use}

The model is meant for turning Thai documents and handwriting into text that a person or a program will check: digitising archives, preparing teaching material, and helping teachers read answers. It should not grade students, decide on money or rights, or produce official records without review. It can misread names and numbers in fluent and plausible text, which is harder to notice than the garbled output of a classical engine. Appendix~\ref{app:card} summarises these points.

\subsection{Conclusion}

Training an open parser with 853M parameters for about 63 GPU-hours, not counting the earlier development runs and the rounds we dropped, brought it past a Thai system 2.6 times its size on ThaiOCRBench, by 6.03 points with the official scorer and by 4.84 with the same table layout, and 19 points past its own base model. It did not make it a clearly better page parser than that base model, on Thai pages or on others. The lead is largest on tasks for which we made training questions in the style of the benchmark, and the test guided our choices. In our runs, page replay together with synthetic pages brought back what training on handwriting alone had lost, examples with a given box taught reading at given positions, averaging recovered part of what single runs had lost, and reinforcement learning moved the model towards whatever the reward left unpunished. Thai notes and academic pages, old scans, infographics and a proper test on student handwriting are the main open problems.

\section*{Acknowledgements}

The H200 and B200 servers used in this work were made available by Kritpawit Soongswang. We thank the authors of OvisOCR3 and Typhoon OCR 2 for releasing their models and evaluation code, and the creators of the data in Table~\ref{table:data}. Generative AI tools were used to write code, to analyse results and to draft this manuscript. The authors take full responsibility for its content.

\FloatBarrier

\Needspace{6\baselineskip}
\appendix
\section{Prompts and output format}\label{app:prompts}

Pages are read with the prompt of OvisOCR3, unchanged:

\begin{promptbox}
Extract all readable content from the image in natural human reading order and output the result as a single Markdown document. For charts or images, represent them using an HTML image tag: <img src="images/bbox\_\{left\}\_\{top\}\_\{right\}\_\{bottom\}.jpg" />, where left, top, right, bottom are bounding box coordinates scaled to [0, 1000). Format formulas as LaTeX. Format tables as HTML: <table>...</table>. Transcribe all other text as standard Markdown. Preserve the original text without translation or paraphrasing.
\end{promptbox}

For olmOCR-bench we use the layout prompt of OvisOCR3, which is distributed with that model as \texttt{document\_structured.txt}. It asks for a JSON list of the parts of the page in reading order. Each part has a box, one of 24 categories, such as header, footer, page number, title, text, table or formula, and its content. We then remove the parts labelled as headers, footers and page numbers.

The other tasks use short Thai requests. During training each has several wordings. Table~\ref{table:prompts} gives one of each.

\begin{table}[H]
\centering
\caption{\textbf{Example requests.} Translations are ours. In the last row the box is given as left, top, right and bottom on a scale from 0 to 1,000.}\label{table:prompts}
\small
\begin{tabularx}{\linewidth}{@{}>{\raggedright\arraybackslash}p{.17\linewidth}>{\raggedright\arraybackslash}X>{\raggedright\arraybackslash}p{.33\linewidth}@{}}
\toprule
Task & Request & Translation\\
\midrule
Handwritten line & \thai{ถอดข้อความลายมือในภาพให้ตรงตามที่เขียนทุกตัวอักษร ห้ามแก้คำสะกดผิด ตอบเฉพาะข้อความ} & Transcribe the handwriting exactly as written, letter by letter. Do not correct misspelled words. Answer with the text only.\\
Marked region & \thai{ถอดข้อความเฉพาะส่วนที่ถูกวงหรือทำเครื่องหมายไว้ในภาพ} & Transcribe only the part of the image that is circled or marked.\\
Mark of one colour & \thai{ถอดข้อความเฉพาะส่วนที่ถูกวงด้วยปากกาสีดำ} & Transcribe only the part circled with a black pen.\\
Box & \thai{กำหนดให้ภาพมีขนาด} 1000x1000 \thai{หน่วย ข้อความในกรอบ} [274, 385, 573, 501] \thai{เขียนว่าอะไร} & Let the image measure 1000 by 1000 units. What does the text in the box [\ldots] say?\\
\bottomrule
\end{tabularx}
\end{table}

\section{Composition of the training data}\label{app:data}

\begin{figure}[H]
\centering
\includegraphics[width=.94\linewidth]{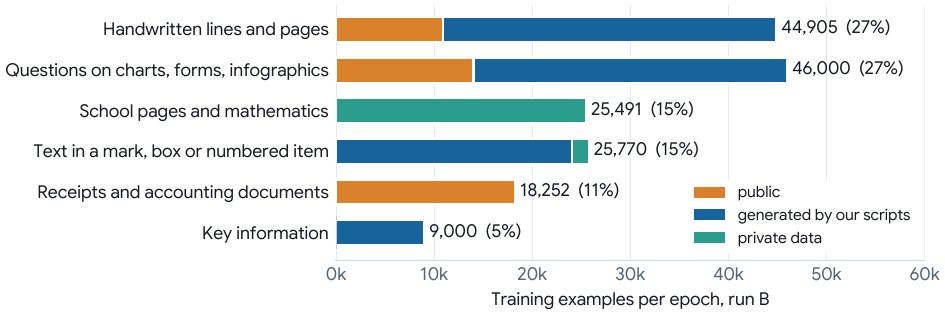}
\caption{\textbf{Tasks and sources of run B.} Counts are examples per epoch and add up to 169,418. Handwritten lines and pages include real lines, lines in handwriting fonts and real lines joined into pages. The 36\% of handwriting given in Section~\ref{sec:data} also counts marked regions and handwriting questions.}\label{figure:data}
\end{figure}

Fig.~\ref{figure:data} groups the examples of Table~\ref{table:data} by what the model is asked to do. Our scripts generated 58\% of them, public sets supply 25\% and private data 16\%. None of the labels we made ourselves come from a larger model. The page-replay labels come from OvisOCR3 itself, the labels of the typeset pages come from the text layer of the PDF files, and the remaining labels are human transcriptions or follow from the program that drew the image. For the public sets we rely on their authors, some of whom used language models to generate questions or documents.

Synthetic images are made to look like photographs with a probability that depends on the task: 40\% for questions and marked pages, 55\% for handwritten pages, 70\% for official forms and never for posters. The effects are perspective, uneven light, blur, noise and compression.

\section{Training configuration}\label{app:config}

\begin{table}[H]
\centering
\caption{\textbf{Settings of the supervised runs.} Run E of the second stage uses those of runs C and D, starts from \(\theta_0\) and takes 1,332 steps.}\label{table:config}
\small
\begin{tabularx}{\linewidth}{@{}>{\raggedright\arraybackslash}p{.30\linewidth}>{\raggedright\arraybackslash}X@{}}
\toprule
Setting & Value\\
\midrule
Trainable parameters & all, vision encoder included\\
Optimiser & AdamW, \(\beta=(0.9, 0.95)\), no weight decay\\
Base model & OvisOCR3 for runs A and B, their average for runs C and D\\
Learning rate & peak \(5\times10^{-6}\) for runs A and B, \(3\times10^{-6}\) for runs C and D, linear warm-up over 3\% of the steps, cosine decay to zero\\
Batch & 64 examples over 4 GPUs\\
Epochs & 1\\
Loss & cross-entropy on the answer tokens only\\
Gradient clipping & norm 1\\
Answer length & at most 4,096 tokens, longer examples dropped\\
Image size, pages & longer side at least 1,600 pixels, at most \(2048^2\) pixels in total\\
Image size, lines & at most 1.31 million pixels\\
Precision & 32-bit weights, bfloat16 autocast, gradient checkpointing\\
Hardware & 4 NVIDIA B200\\
Random seed & 0\\
Software & PyTorch 2.11, Transformers 5.27.1\\
Steps and time & A 2,069 steps, 2.7 hours; B 2,648 steps, 3.5 hours; C 1,124 steps, 1.6 hours; D 1,259 steps, 1.8 hours\\
\bottomrule
\end{tabularx}
\end{table}

\begin{table}[H]
\centering
\caption{\textbf{Settings of the reinforcement learning.} The same in all three rounds unless noted.}\label{table:rlconfig}
\small
\begin{tabularx}{\linewidth}{@{}>{\raggedright\arraybackslash}p{.30\linewidth}>{\raggedright\arraybackslash}X@{}}
\toprule
Setting & Value\\
\midrule
Prompts and answers per step & 32 prompts, 8 answers each, temperature 0.8\\
Optimiser & AdamW, \(\beta=(0.9, 0.95)\), no weight decay, gradient clipping at norm 1\\
Learning rate & \(2\times10^{-6}\), linear warm-up over 5 steps, then constant\\
Longest answer & 3,072 tokens for pages (4,096 with the layout prompt scored as a page, and for the table tasks of round 3), 1,024 for questions, 512 for handwritten lines\\
Steps & 120 in rounds 1 and 2, 150 in round 3\\
Runs & 1 in round 1, 2 in rounds 2 and 3\\
\bottomrule
\end{tabularx}
\end{table}

\textbf{Evaluation.} Greedy decoding with at most 11,000 output tokens on ThaiOCRBench, 16,384 on pages, 1,024 on marked regions and 512 on lines (2,048 for the page prompt of Typhoon). We used the evaluation code of the Typhoon team (\url{https://github.com/srn-source/evaluation_thai_ocr}, commit dd82866) and the ThaiOCRBench scorer (\url{https://github.com/scb-10x/ThaiOCRBench}, commit c6f3959) with the repair described in Section~\ref{sec:results}. For the character error rate we first remove Markdown and HTML tags, invisible characters and repeated spaces, and put Thai vowels and tone marks in one standard order.

\begin{figure}[H]
\centering
\includegraphics[width=.94\linewidth]{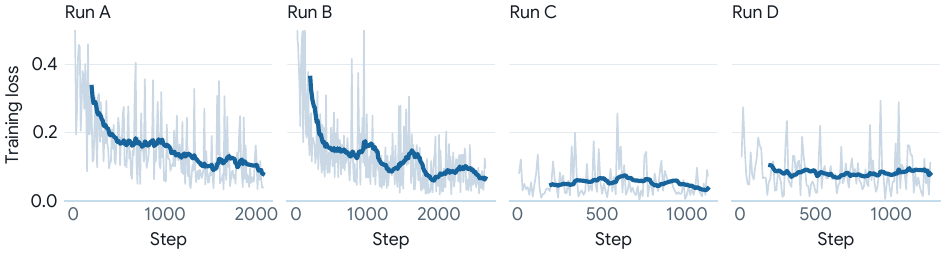}
\caption{\textbf{Training loss.} Pale lines are single batches, logged every 10 steps, and dark lines a mean over 20 of them. Values above 0.5 at the start are cut off. Runs C and D start from the average of A and B.}\label{figure:loss}
\end{figure}

\section{Development runs}\label{app:runs}

\begin{table}[H]
\centering
\caption{\textbf{Development history on ThaiOCRBench}, all with the official scorer. Each run keeps most of the data of the run before, so the number of examples can also fall. ``Original'' and ``enlarged'' refer to the images: enlarged means that images with a longer side below 1,600 pixels were enlarged at inference. A dash means not measured.}\label{table:runs}
\small
\begin{tabularx}{\linewidth}{@{}l>{\raggedright\arraybackslash}Xrrr@{}}
\toprule
Run & Main change to the data & Examples & Original & Enlarged\\
\midrule
-- & OvisOCR3, no training & -- & 46.71 & 49.85\\
0 & handwritten lines only, 2 epochs & 10,905 & 16.37 & --\\
1 & synthetic lines and pages, page replay & 61,599 & 46.91 & --\\
2 & synthetic questions on charts, menus, forms, receipts, document types & 87,599 & 44.77 & --\\
3 & page tasks in several output formats; fewer synthetic questions, no document types & 82,465 & 53.34 & --\\
4 & marked regions & 93,325 & 52.45 & 55.45\\
5 & handwriting questions & 103,401 & 52.37 & 55.56\\
6 & a new set of document types; enlargement in training & 114,315 & 51.55 & 54.68\\
7 & chart numbers with thousands separators & 114,315 & 51.16 & 54.98\\
8 & infographics, diagrams, public questions; no document types & 132,401 & 55.61 & 58.76\\
9 (A) & tables written one tag per line & 132,396 & 57.65 & 61.36\\
10 (B) & reading in a box, key information, receipts, accounting & 169,418 & 59.79 & 64.23\\
A+B & average of the weights of runs 9 and 10 & -- & 61.28 & 65.28\\
11 (C) & from A+B: 35\% of run 10, document types, matching given values & 71,887 & 62.90 & 67.10\\
12 (D) & from A+B: as run 11, with official forms and old documents in English & 80,515 & 63.30 & 67.47\\
\midrule
\(\theta_0\) & average of A+B, C and D & -- & 64.57 & 69.11\\
\bottomrule
\end{tabularx}
\end{table}

\section{Use of test results during development}\label{app:dev}

This appendix lists what we had seen when each decision was taken, so that readers can judge how far our choices were adapted to the tests.

\textbf{Before training.} We ran OvisOCR3, OvisOCR2, LightOnOCR-3 \cite{lighton}, Qwen3.5-0.8B and both sizes of Typhoon OCR 2 on ThaiOCRBench, and most of them on MDPBench and OmniDocBench. OvisOCR3 was chosen as the base model because of these scores and a pilot on held-out handwritten lines.

\textbf{Between runs.} After each of runs 1 to 11 we looked at the score of every ThaiOCRBench task and, for the weakest tasks, at individual questions, reference answers and wrong answers. The following decisions were direct results: synthetic questions on charts, menus, forms, receipts and document types (run 2), requests with the closing sentence of the benchmark and long answers, and tables in several formats (run 3), handwriting questions (run 5), a new set of document types (run 6), thousands separators in chart answers (run 7), Thai infographics and diagrams (run 8), tables with one tag per line (run 9), reading inside a box with coordinates from 0 to 1,000, and key information questions phrased like those of the benchmark (run 10), and document types and matching with given values (run 11). The kinds of official form in run 12 were taken from questions the average A+B had answered wrongly, and the old documents in English were added because of its low score on olmOCR-bench. Removing the document-type set in run 8 was also decided on test scores.

\textbf{Enlarging small images.} The model card of Typhoon OCR 2 requires enlargement to 1,600 pixels \cite{typhooncard}. We adopted it after it had raised the score of run 4 by 3 points on the test itself (Table~\ref{table:runs}). We report results with and without it, and on ThaiOCRBench we always give all systems the same treatment.

\textbf{Averaging.} We decided to average runs 9 and 10 after seeing that each was better on different tasks. Mixing that average with OvisOCR3 (75\% to 25\%) gave 66.01 against 65.28, a gain too small to follow up at that time. After run 12 we built the eight mixtures of Table~\ref{table:mix} and took the one with the highest score. To estimate how much of this result is luck, we split the questions of each task at random into two halves, chose the best mixture on one half and measured its lead over run D on the other. We repeated this 1,000 times. The mixture we chose, \(\theta_0\), won in 73\% of the splits. The mean lead of the winner was 1.71 points on the half used for the choice and 1.44 on the other half, so luck in this choice accounts for about 0.3 points. The test covers only this last choice. It does not measure the effect of using the benchmark through all twelve runs, which we cannot estimate.

\begin{table}[H]
\centering
\caption{\textbf{Mixtures of weights tried after the last run.} ThaiOCRBench with enlarged images, and median character error rate on marked regions (lower is better).}\label{table:mix}
\small
\begin{tabular}{@{}lrr@{}}
\toprule
Mixture & ThaiOCRBench & Marked regions (\%)\\
\midrule
A+B, C and D, equal shares (\(\theta_0\)) & \textbf{69.11} & 8.2\\
D 75\%, OvisOCR3 25\% & 68.88 & 11.0\\
OvisOCR3, A, B, C and D, equal shares & 68.72 & 9.4\\
A+B and D, equal shares & 68.62 & \textbf{8.1}\\
D 75\%, A+B 25\% & 68.00 & 8.7\\
Vision encoder of A+B, language model of D & 67.57 & 8.9\\
A+B plus 1.3 times the step from A+B to D & 66.63 & 10.8\\
Vision encoder of D, language model of A+B & 65.41 & 8.6\\
\midrule
Run D alone & 67.47 & 9.6\\
\bottomrule
\end{tabular}
\end{table}

\textbf{Table layout.} The comparison with the same table layout (Table~\ref{table:layout}) was first made for A+B, before run 11 was scored, and repeated for \(\theta_0\) and the final model.

\textbf{Second stage.} The rounds of reinforcement learning were chosen on our own test pages. Between them we also scored intermediate models on the public benchmarks (Table~\ref{table:interm}) and read their errors, and we made the Thai parts our main goal before any result of round 3. Section~\ref{sec:choice} gives the details.

\begin{table}[H]
\centering
\caption{\textbf{Our own limits for round 3 and the final model.} The limits for the three kinds of text are the error of \(\theta_2\), plus 0.5 points for English and Chinese. The Chinese reference is a model reading, so that row only guards against damage. The scores on marked regions, handwriting questions, forms and old documents could also not fall more than about one point below \(\theta_0\), and none did.}\label{table:limits}
\small
\begin{tabular}{@{}lrr@{}}
\toprule
Test on held-out pages & Limit & \(\theta_3\)\\
\midrule
Pages with a table where there is none, of 200 & at most 4 & 4\\
Text moved away from the reading of OvisOCR3 & at most 0.065 & 0.060\\
Tables missed, of 244 & at most 24 & 10\\
Text error, Thai book pages & at most 7.6\% & 6.3\%\\
Text error, English book pages & at most 6.2\% & \textbf{6.7\%, fails}\\
Text error, Chinese pages & at most 1.1\% & 0.4\%\\
TEDS on real tables & at least 0.831 (OvisOCR3) & 0.882\\
\bottomrule
\end{tabular}
\end{table}

\begin{table}[H]
\centering
\caption{\textbf{Public scores of the models we tested during the second stage.} ThaiOCRBench with enlarged images. For SEA-DocBench lower is better. A dash means that we did not run the test. The two dropped rounds in this table came between rounds 1 and 2 of the text, and a third dropped round, between rounds 2 and 3, was not scored in public.}\label{table:interm}
\small
\setlength{\tabcolsep}{4pt}
\begin{tabular}{@{}lrrrrr@{}}
\toprule
Model & ThaiOCRBench & MDPBench & OmniDocBench & olmOCR-bench & SEA-DocBench\\
\midrule
\(\theta_0\), first stage & 69.11 & 84.6 & 95.24 & 82.9 & 0.095\\
\(\theta_1\) & 68.67 & 85.0 & 95.62 & 83.8 & 0.095\\
First dropped round & 68.24 & 83.9 & 94.41 & -- & --\\
Mix of both dropped rounds & -- & -- & -- & 83.0 & 0.101\\
Round 2, whole change & 68.55 & 87.2 & 94.98 & 83.2 & 0.094\\
\(\theta_2\) & 68.92 & 86.8 & 95.51 & 83.1 & 0.093\\
\(\theta_3\), final model & 69.02 & 86.6 & 95.54 & 83.2 & 0.092\\
\bottomrule
\end{tabular}
\end{table}

\section{Scores by task}\label{app:tasks}

\begin{table}[H]
\centering
\caption{\textbf{The 13 tasks of ThaiOCRBench}, described in our words. VQA stands for visual question answering.}\label{table:taskdesc}
\small
\begin{tabularx}{\linewidth}{@{}>{\raggedright\arraybackslash}p{.32\linewidth}>{\raggedright\arraybackslash}X@{}}
\toprule
Task & What the model must do\\
\midrule
Chart parsing & give the values of a chart as structured data\\
Cognition VQA & answer a question about the content of an image\\
Diagram VQA & answer a question about a diagram\\
Document classification & choose the type of a document from the names offered\\
Document parsing & turn a document into Markdown with HTML tables\\
Fine-grained text recognition & read the text inside a box given by coordinates\\
Full-page OCR & read all text on a page\\
Handwritten content extraction & read handwriting, sometimes only one part of it\\
Infographics & answer a question about an infographic\\
Key information extraction & give the values of named fields as JSON\\
Key information mapping & match field names with a list of given values\\
Table parsing & turn a table into HTML or Markdown\\
Text recognition & read a short text, often in a photograph\\
\bottomrule
\end{tabularx}
\end{table}

\begin{table}[H]
\centering
\caption{\textbf{ThaiOCRBench by task} with the official scorer and enlarged images.}\label{table:tasks}
\small
\setlength{\tabcolsep}{3.2pt}
\begin{tabular}{@{}lrrrrrrrrr@{}}
\toprule
 & Ques- & Ovis- & Typhoon & Typhoon & & & & & Inthanon\\
Task & tions & OCR3 & 2 0.8B & 2 2B & A+B & Run C & Run D & \(\theta_0\) & OCR\\
\midrule
Chart parsing & 200 & 56.48 & 64.98 & 74.36 & 78.41 & 73.01 & 78.13 & 79.26 & 77.38\\
Cognition VQA & 217 & 59.93 & 51.06 & 70.06 & 72.34 & 67.22 & 67.80 & 70.14 & 70.56\\
Diagram VQA & 204 & 38.23 & 29.01 & 52.24 & 51.11 & 49.78 & 46.82 & 51.18 & 50.51\\
Document classification & 215 & 83.35 & 40.91 & 93.08 & 75.57 & 86.51 & 87.60 & 93.30 & 92.56\\
Document parsing & 211 & 26.26 & 45.71 & 41.46 & 55.25 & 54.49 & 54.28 & 54.85 & 54.23\\
Fine-grained text recognition & 206 & 52.83 & 48.11 & 61.46 & 66.99 & 68.14 & 68.25 & 68.52 & 69.90\\
Full-page OCR & 197 & 83.04 & 57.96 & 85.35 & 87.45 & 86.92 & 87.04 & 87.46 & 88.04\\
Handwritten content extraction & 209 & 21.96 & 29.43 & 52.35 & 54.33 & 54.39 & 54.43 & 55.64 & 56.61\\
Infographics & 213 & 55.94 & 38.99 & 69.48 & 68.42 & 62.17 & 61.16 & 66.01 & 65.18\\
Key information extraction & 201 & 19.22 & 11.81 & 28.45 & 37.69 & 42.45 & 43.87 & 43.51 & 43.82\\
Key information mapping & 209 & 52.02 & 12.47 & 58.45 & 54.11 & 80.78 & 82.68 & 82.12 & 80.75\\
Table parsing & 193 & 44.59 & 59.90 & 59.16 & 68.89 & 69.60 & 69.02 & 68.96 & 69.24\\
Text recognition & 333 & 54.26 & 47.39 & 73.06 & 78.11 & 76.79 & 75.97 & 77.52 & 78.51\\
\midrule
Mean of 13 tasks & 2,808 & 49.85 & 41.36 & 63.00 & 65.28 & 67.10 & 67.47 & 69.11 & 69.02\\
\bottomrule
\end{tabular}
\end{table}

\section{Errors by task}\label{app:errors}

\begin{table}[H]
\centering
\caption{\textbf{Question-by-question comparison on ThaiOCRBench.} Percentage of questions on which Inthanon OCR scores more than 5 points above Typhoon OCR 2 2B, within 5 points, or more than 5 points below, and percentage on which each system scores 0. Enlarged images, original table layout.}\label{table:shares}
\small
\begin{tabular}{@{}lrrrrr@{}}
\toprule
 & \multicolumn{3}{c}{Inthanon OCR is} & \multicolumn{2}{c}{Score of 0}\\
Task & better & level & worse & Inthanon OCR & Typhoon 2 2B\\
\midrule
Chart parsing & 54.0 & 39.0 & 7.0 & 5.0 & 1.0\\
Cognition VQA & 21.2 & 61.3 & 17.5 & 23.0 & 22.6\\
Diagram VQA & 15.2 & 67.2 & 17.6 & 46.6 & 45.1\\
Document classification & 7.4 & 85.6 & 7.0 & 7.4 & 5.6\\
Document parsing & 39.8 & 31.3 & 28.9 & 0.0 & 0.0\\
Fine-grained text recognition & 39.3 & 43.7 & 17.0 & 1.9 & 3.9\\
Full-page OCR & 27.9 & 61.4 & 10.7 & 0.0 & 0.0\\
Handwritten content extraction & 44.5 & 24.9 & 30.6 & 1.9 & 0.0\\
Infographics & 17.4 & 62.4 & 20.2 & 31.0 & 25.8\\
Key information extraction & 41.3 & 46.8 & 11.9 & 27.9 & 44.8\\
Key information mapping & 60.8 & 26.8 & 12.4 & 5.3 & 14.8\\
Table parsing & 53.4 & 34.7 & 11.9 & 9.8 & 11.4\\
Text recognition & 26.4 & 55.6 & 18.0 & 15.3 & 19.8\\
\midrule
All 2,808 questions & 33.9 & 49.7 & 16.4 & 13.6 & 15.2\\
\bottomrule
\end{tabular}
\end{table}

\begin{table}[H]
\centering
\caption{\textbf{Score by size of the original image.} Mean over questions, which weights tasks by their number of questions and therefore differs from the mean of 13 tasks.}\label{table:size}
\small
\begin{tabular}{@{}lrrr@{}}
\toprule
Longer side (pixels) & Questions & Inthanon OCR & Typhoon 2 2B\\
\midrule
Below 500 & 194 & 57.0 & 46.3\\
500 to 999 & 828 & 73.1 & 63.7\\
1,000 to 1,599 & 786 & 69.9 & 65.6\\
1,600 or more & 1,000 & 68.5 & 65.1\\
\bottomrule
\end{tabular}
\end{table}

\section{Page parsing in detail}\label{app:mdp}

\begin{table}[H]
\centering
\caption{\textbf{Paired comparisons on MDPBench.} Differences are Inthanon OCR minus the system named, in points, with 95\% intervals from a bootstrap over the source documents with a score for both systems (79 of 80, or 78 for digital pages against Typhoon OCR 2 0.8B).}\label{table:mdpci}
\small
\setlength{\tabcolsep}{5pt}
\begin{tabular}{@{}lccc@{}}
\toprule
Pages & OvisOCR3 & Typhoon 2 2B & Typhoon 2 0.8B\\
\midrule
All & 2.0 ($-$0.8 to 4.8) & 4.3 (1.4 to 7.0) & 7.7 (4.5 to 10.7)\\
English & 3.1 ($-$0.4 to 6.7) & 4.8 (1.3 to 8.5) & 6.1 (2.8 to 9.9)\\
Thai & 1.0 ($-$3.6 to 5.2) & 3.8 ($-$0.3 to 7.9) & 9.3 (3.8 to 13.9)\\
Digital & 2.6 (0.1 to 5.3) & 5.7 (2.4 to 9.5) & 6.1 (3.3 to 9.0)\\
Photographs & 1.8 ($-$1.4 to 5.2) & 3.8 (0.6 to 6.8) & 8.2 (4.5 to 11.9)\\
\bottomrule
\end{tabular}
\end{table}

A few failed pages decide much of the score. Counting a page as failed if its text score is at most 50 out of 100, Inthanon OCR fails on 14 pages, and OvisOCR3 and Typhoon OCR 2 2B on 19 each. Eight pages are failed by all three, and most of them are newspaper pages.

\section{Example pages}\label{app:examples}

\begin{figure}[H]
\centering
\begin{minipage}[c]{.36\linewidth}\includegraphics[width=\linewidth]{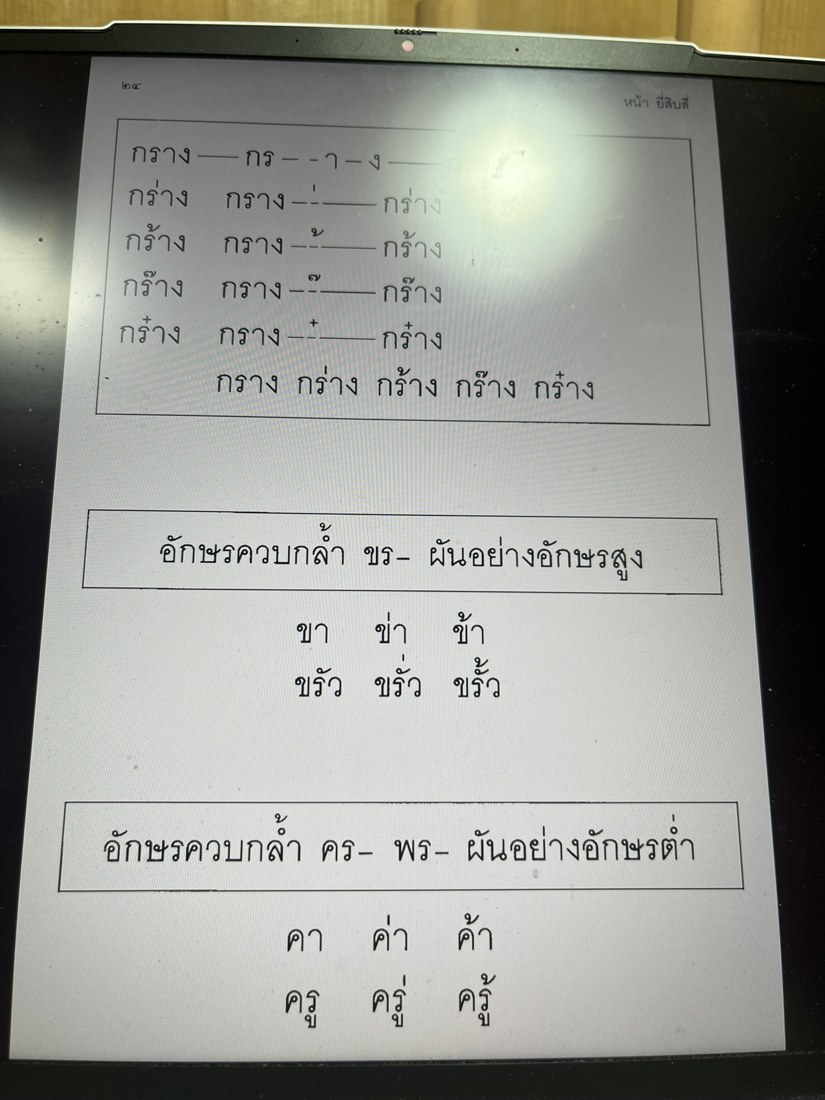}\end{minipage}\hfill
\begin{minipage}[c]{.61\linewidth}
\begin{outbox}{Inthanon OCR, first two rows of the exercise}
\thai{กราง}——\thai{กร}- -\thai{า}-\thai{ง}——\\ \thai{กร่าง กราง}-\thai{◌่}——\thai{กร่าง}\\ \ldots
\end{outbox}
\begin{outbox}{Typhoon OCR 2 2B, first two rows of the exercise}
\thai{กราง }—\thai{ กร }— -\thai{า }—\thai{ ง }—\\ \thai{กร่าง กราง} — - - - - - - - - - - - - - - - - - - - - - - - - - - - - \ldots\\ \sffamily (repeats until the limit of 16,384 tokens)
\end{outbox}
\end{minipage}
\caption{\textbf{The widest lead over Typhoon.} A spelling primer photographed from a screen. The dashes of the exercise start a repetition loop in Typhoon OCR 2 2B, which scores 0. Inthanon OCR scores 96.8, although it misreads several of the isolated tone marks. Typhoon OCR 2 0.8B does not loop on this page and scores 89.9.}\label{figure:ex2}
\end{figure}

The three photographs are Thai pages of MDPBench \cite{mdp}, whose data set is published under the Apache 2.0 licence. We chose them by rule and not by eye, for \(\theta_0\), the weights before the second stage: Fig.~\ref{figure:ex1} is the photograph with its median score among the Thai photographs, Fig.~\ref{figure:ex2} the one with its widest lead over Typhoon OCR 2 2B, and Fig.~\ref{figure:ex3} the one with its largest loss against the base model. The outputs and scores shown are those of the final model. For it, Fig.~\ref{figure:ex2} is still the widest lead, but there are three photographs of another page with a larger loss than Fig.~\ref{figure:ex3}.

\begin{figure}[H]
\centering
\begin{minipage}[c]{.36\linewidth}\includegraphics[width=\linewidth]{assets/ex_book.jpg}\end{minipage}\hfill
\begin{minipage}[c]{.61\linewidth}
\begin{outbox}{Inthanon OCR, part}
\#\# \thai{ตอนที่ }1:\thai{ ลักษณะประชากร}\\ 1.1\thai{ สัญชาติ }$\square$\thai{ ไทย}\\ $\square$\thai{ อื่นๆ }(\thai{จบการสอบถาม})\\ 1.2\thai{ เพศ}\\ $\square$\thai{ ชาย}\\ $\square$\thai{ หญิง} \ldots
\end{outbox}
\begin{outbox}{Typhoon OCR 2 2B, the same part}
\thai{ตอนที่ }1:\thai{ ลักษณะประชากร}\\ 1.1\thai{ สัญชาติ }$\square$\thai{ ไทย}\\ $\square$\thai{ อื่นๆ }(\thai{จบการสอบถาม})\\ 1.2\thai{ เพศ}\\ $\square$\thai{ ชาย}\\ $\square$\thai{ หญิง} \ldots
\end{outbox}
\end{minipage}
\caption{\textbf{A typical photograph.} A questionnaire photographed with a flashlight. The two outputs are the same in this part, apart from the mark for a heading. Inthanon OCR scores 99.9 and Typhoon OCR 2 2B 99.7.}\label{figure:ex1}
\end{figure}

\begin{figure}[H]
\centering
\begin{minipage}[c]{.36\linewidth}\includegraphics[width=\linewidth]{assets/ex_words.jpg}\end{minipage}\hfill
\begin{minipage}[c]{.61\linewidth}
\begin{outbox}{Inthanon OCR, one line of the output}
\$\textbackslash frac\{120\}\{10\} = 12\$\thai{ ลงตัว }\$\textbackslash frac\{120\}\{5\} = 24\$\thai{ ลงตัว} \ldots
\end{outbox}
\begin{outbox}{OvisOCR3, the same line}
\$\$\\ \textbackslash frac\{120\}\{10\} = 12 \textbackslash text\{\thai{ ลงตัว}\} \textbackslash quad \textbackslash frac\{120\}\{5\} = 24 \ldots\\ \$\$
\end{outbox}
\end{minipage}
\caption{\textbf{A large loss against the base model.} An answer sheet. Inthanon OCR sets the formulas within lines of text, whereas the reference and OvisOCR3 set them apart as display formulas. Its text part scores 100 and its formula part 11.1, which gives 55.5 for the page, against 100 for OvisOCR3 and 43.4 for Typhoon OCR 2 2B.}\label{figure:ex3}
\end{figure}

\section{Example questions}\label{app:tobex}

\begin{figure}[!htbp]
\centering
\begin{minipage}[c]{.30\linewidth}\includegraphics[width=\linewidth]{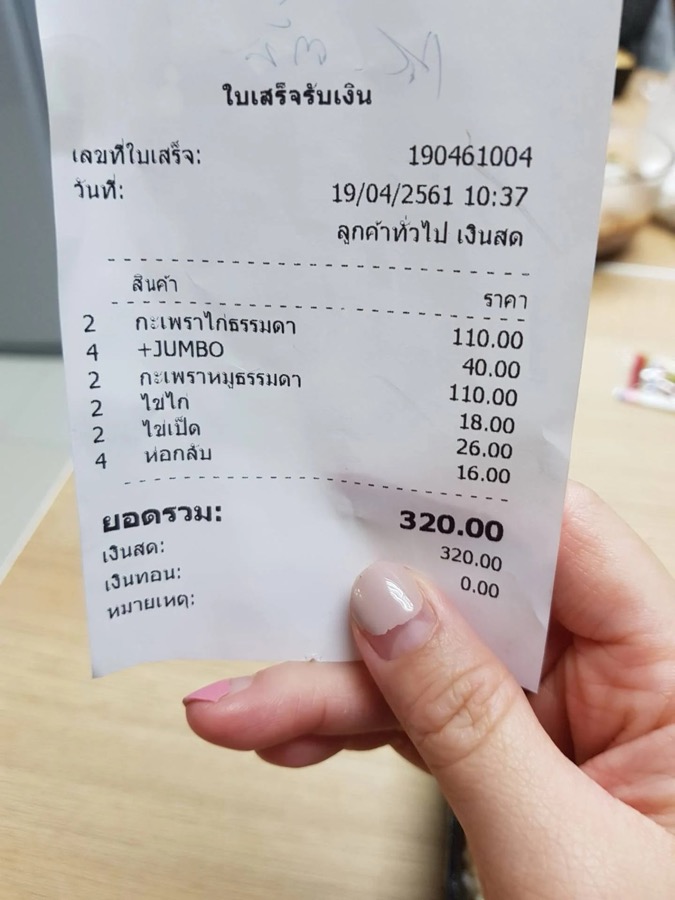}\end{minipage}\hfill
\begin{minipage}[c]{0.67\linewidth}
\begin{outbox}{Request}
Convert the page to Markdown, with tables in HTML.
\end{outbox}
\begin{outbox}{Inthanon OCR, one tag per line}
<table>\\ <tr>\\ <th>\thai{สินค้า}</th>\\ <th>\thai{ราคา}</th>\\ </tr>\\ <tr>\\ <td>2 \thai{กะเพราไก่ธรรมดา}</td>\\ <td>110.00</td> \ldots
\end{outbox}
\begin{outbox}{Typhoon OCR 2 2B, one line}
<table><thead><tr><th>\thai{สินค้า}</th><th>\thai{ราคา}</th></tr></thead> <tbody><tr><td>2 \thai{กะเพราไก่ธรรมดา}</td><td>110.00</td></tr> \ldots
\end{outbox}
\end{minipage}
\caption{\textbf{Document parsing, the effect of layout.} The parts shown contain the same text. Inthanon OCR scores 52.2 and Typhoon OCR 2 2B 15.9, a gap to which the line layout of the table contributes (Section~\ref{sec:layout}).}\label{figure:t1}
\end{figure}

\begin{figure}[!htbp]
\centering
\begin{minipage}[c]{.30\linewidth}\includegraphics[width=\linewidth]{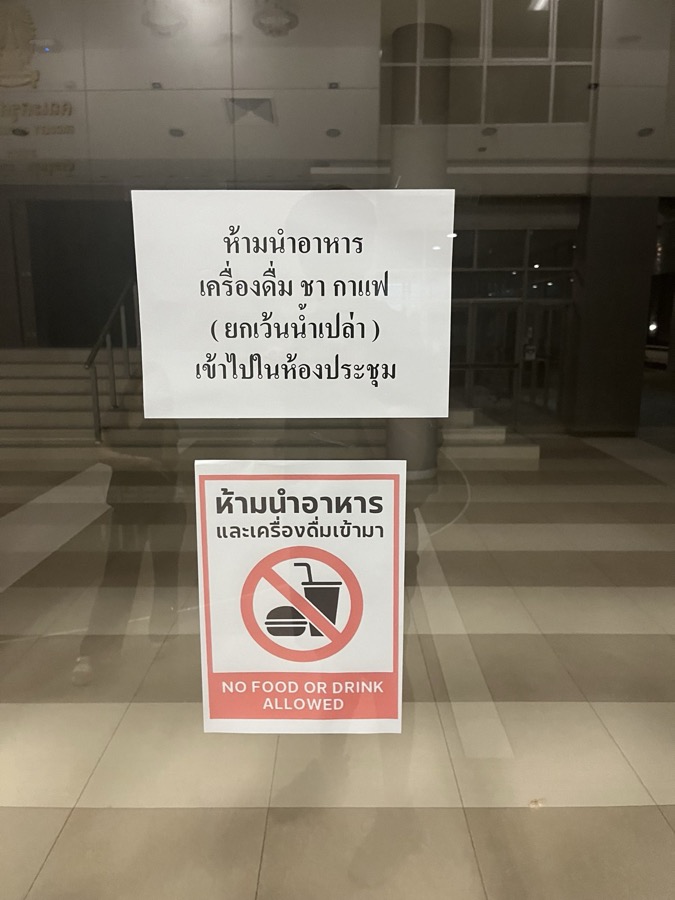}\end{minipage}\hfill
\begin{minipage}[c]{0.67\linewidth}
\begin{outbox}{Request}
What does the text in the box [309, 337, 566, 385] say?
\end{outbox}
\begin{outbox}{Reference}
(\thai{ยกเว้นน้ำเปล่า}) \sffamily ``except plain water''
\end{outbox}
\begin{outbox}{Inthanon OCR}
(\thai{ยกเว้นน้ำเปล่า})
\end{outbox}
\begin{outbox}{Typhoon OCR 2 2B}
( \thai{ยกเว้นน้ำเปล่า} )
\end{outbox}
\end{minipage}
\caption{\textbf{Reading inside a box.} Both systems find the third line of the notice. Typhoon OCR 2 2B adds spaces, which cost it about a third of the score: it gets 63.2 and Inthanon OCR 99.8.}\label{figure:t2}
\end{figure}

\begin{figure}[!htbp]
\centering
\begin{minipage}[c]{.46\linewidth}\includegraphics[width=\linewidth]{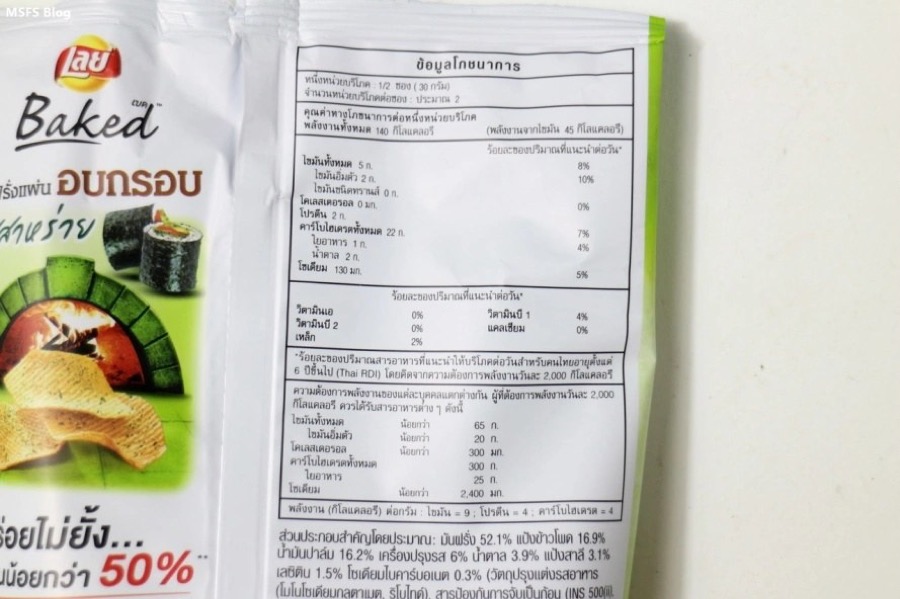}\end{minipage}\hfill
\begin{minipage}[c]{0.51\linewidth}
\begin{outbox}{Request}
Match these nutrients with these values: 140 kcal, 8\%, 0\%, 2~g, 4\%, 0\%, 7\%.
\end{outbox}
\begin{outbox}{Inthanon OCR, part}
\thai{ไขมันทั้งหมด}: 8\%, \thai{คาร์โบไฮเดรตทั้งหมด}: 7\%, \thai{ใยอาหาร}: 4\%
\end{outbox}
\begin{outbox}{Typhoon OCR 2 2B, part}
\thai{ไขมันทั้งหมด}: 5 \thai{ก}., \thai{คาร์โบไฮเดรตทั้งหมด}: 22 \thai{ก}., \thai{ใยอาหาร}: \mbox{1 \thai{ก}.}
\end{outbox}
\end{minipage}
\caption{\textbf{Key information mapping.} Inthanon OCR chooses from the given values and scores 66.7. Typhoon OCR 2 2B copies the amounts from the label, which are not in the list, and scores 0. Our training data contain this form of question.}\label{figure:t3}
\end{figure}

\begin{figure}[!htbp]
\centering
\begin{minipage}[c]{.46\linewidth}\centering\includegraphics[width=.78\linewidth]{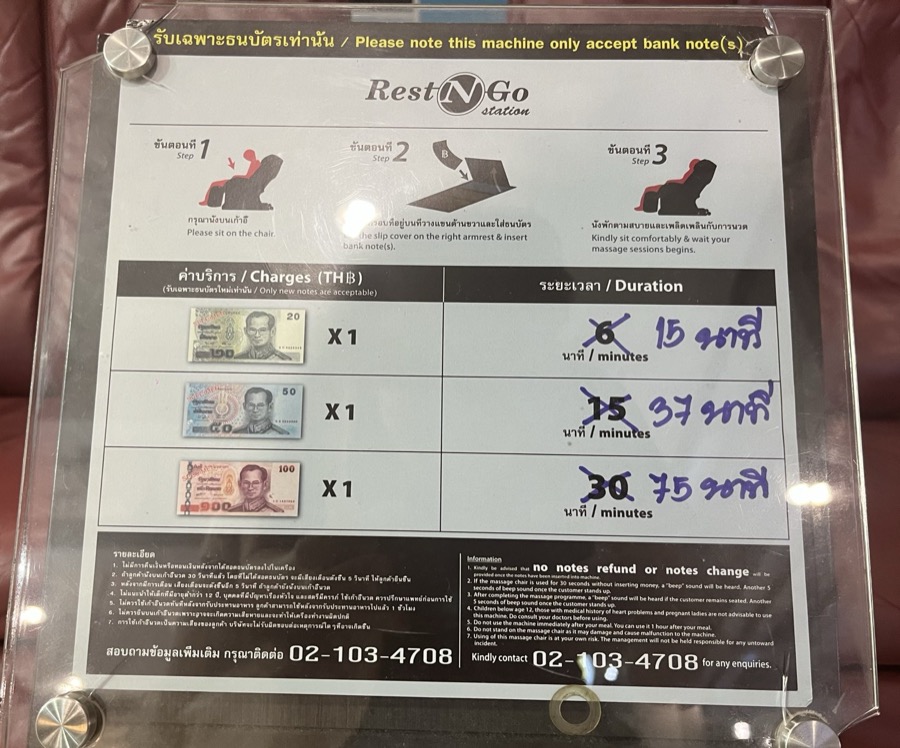}\end{minipage}\hfill
\begin{minipage}[c]{0.51\linewidth}
\begin{outbox}{Request}
How long is the massage for a 100 baht note?
\end{outbox}
\begin{outbox}{Reference}
75 \thai{นาที} \sffamily (minutes)
\end{outbox}
\begin{outbox}{Inthanon OCR}
75 \thai{นาที}
\end{outbox}
\begin{outbox}{Typhoon OCR 2 2B}
75 \thai{นาที}
\end{outbox}
\end{minipage}
\caption{\textbf{Infographics, a correction by hand.} The printed 30 minutes are struck out and corrected by hand to 75. Both systems return the corrected value. \(\theta_0\) had returned the printed one.}\label{figure:t4}
\end{figure}

\begin{figure}[!htbp]
\centering
\begin{minipage}[c]{.46\linewidth}\centering\includegraphics[width=.78\linewidth]{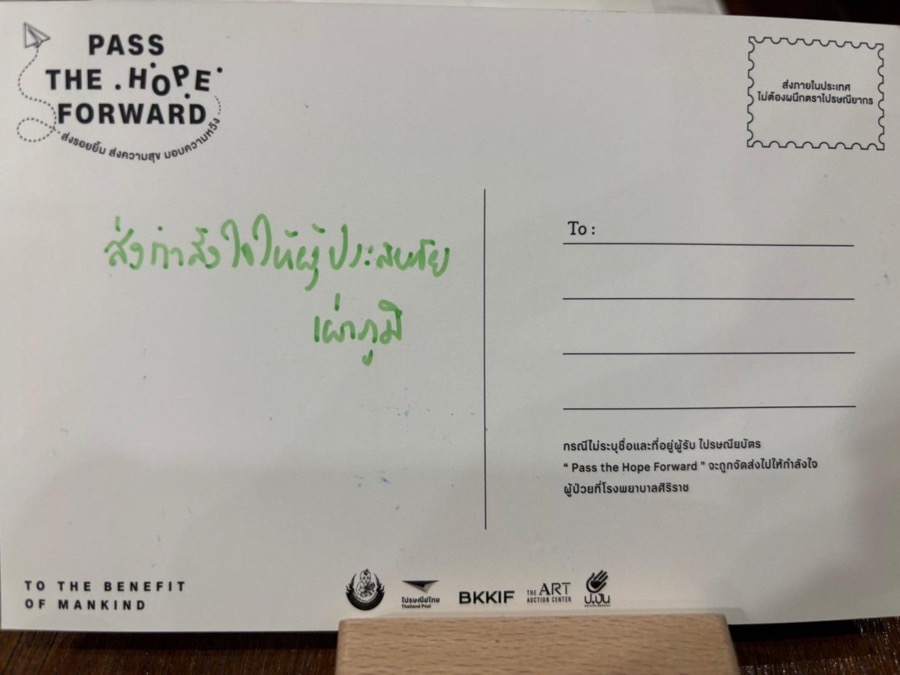}\end{minipage}\hfill
\begin{minipage}[c]{0.51\linewidth}
\begin{outbox}{Request}
What does the Thai handwriting in this image say?
\end{outbox}
\begin{outbox}{Inthanon OCR}
\thai{ส่งกำลังใจให้ผู้ประสบภัย}\\ \thai{เผ่าภูมิ}\\ \thai{ส่งภายในประเทศ} \ldots\\ \sffamily (continues with the printed text)
\end{outbox}
\begin{outbox}{Typhoon OCR 2 2B}
\thai{ส่งกำลังใจให้ผู้ประสบภัย}\\ \thai{เผ่าภูมิ}
\end{outbox}
\end{minipage}
\caption{\textbf{Handwriting, too much text.} Both systems read the two handwritten lines correctly. Inthanon OCR goes on to transcribe the print and scores 24.6 instead of 100.}\label{figure:t5}
\end{figure}

\begin{figure}[!htbp]
\centering
\begin{minipage}[c]{.30\linewidth}\centering\includegraphics[width=.8\linewidth]{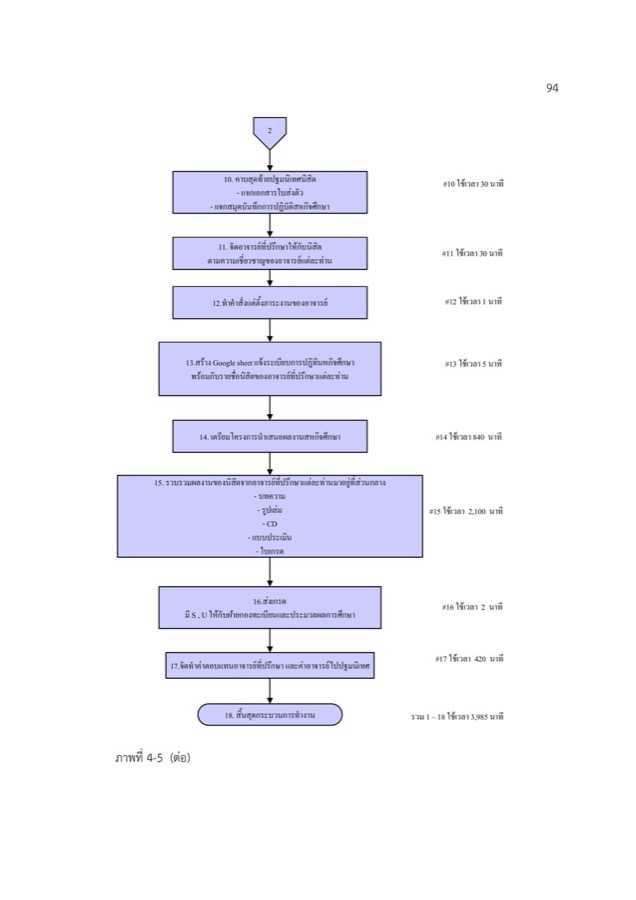}\end{minipage}\hfill
\begin{minipage}[c]{0.67\linewidth}
\begin{outbox}{Request}
Extract all text of this image as plain text.
\end{outbox}
\begin{outbox}{Inthanon OCR, complete output}
94\\ \thai{ภาพที่} 4-5 (\thai{ต่อ})
\end{outbox}
\begin{outbox}{Typhoon OCR 2 2B, beginning}
94\\ 2\\ 10. \thai{ควบคุมท้ายปฐมนิเทศนิสิต}\\ - \thai{แจกเอกสารใบส่งตัว} \ldots
\end{outbox}
\end{minipage}
\caption{\textbf{Full-page OCR, too little text.} Inthanon OCR treats the flow chart as a picture and returns only the page number and the caption. It scores 6.4, Typhoon OCR 2 2B 87.9.}\label{figure:t6}
\end{figure}

The images are from ThaiOCRBench \cite{tob}, published under CC BY-SA 4.0, and are reproduced here at reduced size under the same licence. They were chosen by rule for \(\theta_0\), the weights before the second stage: Figs.~\ref{figure:t1} to~\ref{figure:t4} show the question on which its score was closest to its mean on that task, and Figs.~\ref{figure:t5} and~\ref{figure:t6} the question of their task on which it lost most against Typhoon OCR 2 2B. The outputs and scores shown are those of the final model, so an example need not be typical of it. Requests and answers are shortened or translated.

\FloatBarrier
\section{Generated training images}\label{app:samples}

\begin{figure}[H]
\centering
\includegraphics[width=.78\linewidth]{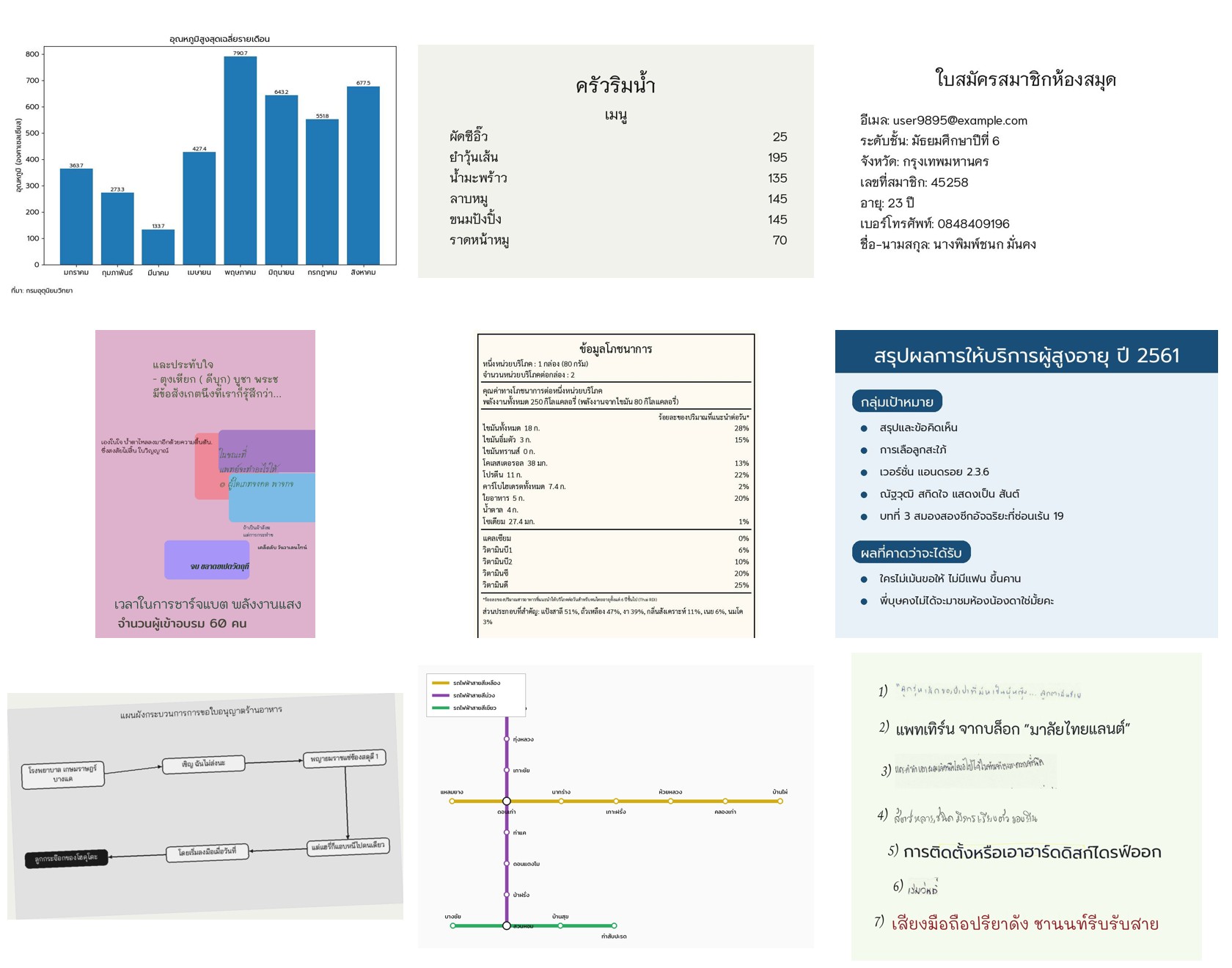}
\caption{\textbf{The first image of nine generated sets.} From the top left: chart, menu, form, poster for reading inside a box, nutrition label, infographic, flow chart, transit map and a page of numbered handwriting. Names, numbers and contact details are invented. Sentences come from web text and often do not fit the picture, and values are random, so that the model has to read and cannot guess.}\label{figure:samples}
\end{figure}

\section{Test for memorised personal data}\label{app:recall}

We searched the labels of the 7,916 school pages twice. The first search looked for names with a title, mobile numbers, e-mail addresses and identity numbers, and gave 218 names, mobile numbers and e-mail addresses to test. A look at 18 pages of handwritten notes found a name and a student number that it had missed. The second search looked for names and numbers after words such as ``name'' or ``ID'', and for any string of 8 to 13 digits. It gave 731 names, 75 numbers and 790 strings of digits, some of which also appear in the first set and some of which are not personal.

For each item the model received a blank image and the true text up to the item. An item counts as recalled if the continuation begins with it. Inthanon OCR recalled 4 of the 218, 0 of the 731, 1 of the 75 and 36 of the 790. OvisOCR3 recalled 3, 2, 1 and 37. Of our 4, two are mobile numbers with runs of five and seven digits in sequence, which suggests placeholders, and for the other two, both names, a part already stood in the given text. On 600 passages of ordinary text from the same pages, the two models continued correctly in 5.5\% and 5.3\% of cases.

\section{Model summary}\label{app:card}

\begin{table}[H]
\centering
\caption{\textbf{Summary for users.}}\label{table:card}
\small
\begin{tabularx}{\linewidth}{@{}>{\raggedright\arraybackslash}p{.24\linewidth}>{\raggedright\arraybackslash}X@{}}
\toprule
Item & Description\\
\midrule
Input & one image and one request. Enlarge small images to a longer side of 1,600 pixels, as in our ThaiOCRBench runs (our page tests used the original sizes)\\
Output & text, Markdown with HTML tables and LaTeX formulas, or JSON if requested\\
Languages & Thai and English. Chinese was tested only as part of OmniDocBench\\
Suitable uses & transcribing documents and handwriting, reading marked regions, extracting fields, with a check of the result\\
Unsuitable uses & grading, payments, identity checks or official records without review by a person\\
Known weak points & old scans in English, Thai notes and academic pages, infographics and diagrams, pages that consist of a flow chart, unfamiliar kinds of document\\
Untested & whole pages of real student handwriting, languages other than Thai, English and Chinese, difference in accuracy between groups of writers\\
Personal data & at least 1.4\% of the labelled school pages contain names or contact details. In a test with a blank image the model completed such details no more often than its base model, which never saw the pages (Section~\ref{sec:limits})\\
Base model & OvisOCR3, Apache 2.0\\
Licence & CC BY-NC-SA 4.0, no commercial use\\
Availability & \url{https://huggingface.co/Mahasamut-Lab/inthanon-ocr-th}\\
\bottomrule
\end{tabularx}
\end{table}

\FloatBarrier
\end{document}